\documentclass[10pt,twocolumn,letterpaper]{article}
\usepackage{cvpr}
\usepackage{amsmath,amssymb,amsthm,mathtools,bm,booktabs,graphicx,xcolor,enumitem,adjustbox}
\definecolor{cvprblue}{rgb}{0.21,0.49,0.74}
\usepackage[pagebackref,breaklinks,colorlinks,allcolors=cvprblue]{hyperref}

\newtheorem{proposition}{Proposition}
\newtheorem{lemma}{Lemma}
\newcommand{\tr}{\operatorname{tr}}

\newcommand{\E}{\mathbb{E}}
\newcommand{\Cov}{\operatorname{Cov}}
\newcommand{\Var}{\operatorname{Var}}
\newcommand{\xhat}{\hat{x}_0}

\title{Late Activation: A Better Reward--Diversity Trade-off\\for RL-Tuned Flow Models}
\author{%
Runguo Li$^{1,*}$\quad Zijia Wang$^{2}$\quad Minglei Wang$^{3}$\quad Aizierjiang Aiersilan$^{4}$\\[3pt]
Liang He$^{5}$\quad Xi Xiao$^{6}$\quad Zixia Wang$^{7}$\quad Dezhen Lu$^{8}$\quad Qingpo Wu$^{9}$\\[6pt]
{\small $^{1}$UIUC\quad $^{2}$University of Oxford\quad $^{3}$University of Science and Technology of China\quad $^{4}$George Washington University\quad $^{5}$Tongji University}\\[2pt]
{\small $^{6}$University of Alabama at Birmingham\quad $^{7}$University of Exeter\quad $^{8}$Eberhard-Karls-Universit{\"a}t T{\"u}bingen\quad $^{9}$Peking University}\\[4pt]
{\small $^{*}$Corresponding author: \texttt{runguol2@illinois.edu}}%
}

\begin{document}
\twocolumn[{%
\renewcommand\twocolumn[1][]{#1}%
\maketitle
\begin{center}
  \includegraphics[width=\textwidth]{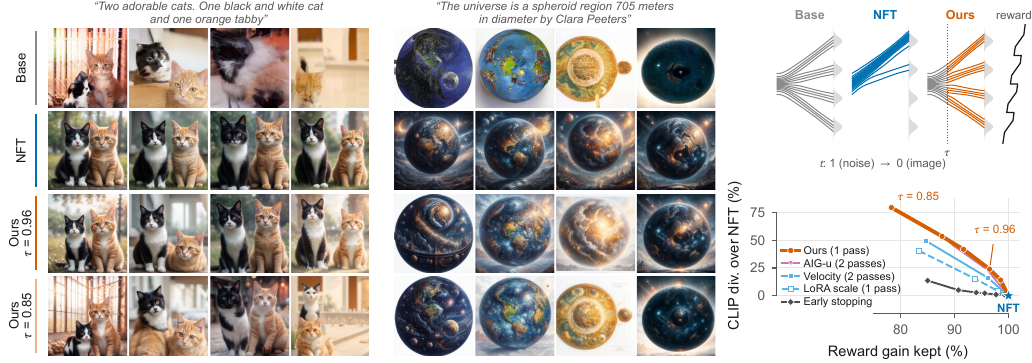}
  \captionof{figure}{Late activation on one paper-scale NFT adapter (SD3.5-M, PickScore, 500 rollouts). \textbf{Left:} two held-out prompts, four seeds each, from the same noise under the base model, the adapter on the whole path (NFT), and the adapter off for $t > \tau$ (ours). NFT gives nearly one image for all seeds. With $\tau = 0.96$ the spheres keep more of the base model's colors and backgrounds while the cats keep NFT's layout; with $\tau = 0.85$ both keep the base model's layouts (all 16 prompts: supplement). \textbf{Top right:} a 1-d toy with exact flows, whose reward (right) favors the upper side of every mode and slightly the top one. Tilting the whole path (NFT) sends all samples to one mode; late activation keeps each sample's base-flow mode above $\tau$, then moves it to its high-reward side. \textbf{Bottom right:} ways to give up part of NFT's gain for diversity (two training seeds; Sec.~\ref{sec:exp-frontier}). Keeping 96\% of the gain ($\tau = 0.96$), late activation raises CLIP diversity over NFT by 24\%, against 16\% for velocity scaling and 2\% for early stopping, and matches AIG-u at half its passes per step.}
  \label{fig:teaser}
\end{center}
\vspace{0.6em}
}]

\begin{abstract}
Online reinforcement learning (RL) has become a standard way to align text-to-image flow models with human preferences, but it erodes a property users value as much as quality: variety. After RL tuning, the images for one prompt converge on one composition; on SD3.5-Medium tuned with DiffusionNFT, held-out CLIP diversity falls to 38\% of the base model's. Rather than retrain with a new objective, as most existing remedies do, we ask where along the sampling path diversity is lost and whether the reward needs that loss. Switching the adapter off by noise level reveals a sharp asymmetry: the collapse happens in the first few high-noise steps, where the adapter steers every seed toward the same layout, while the reward added there is largely redundant, since later steps recover it from the base model's own composition. Training needs these steps; sampling does not. We therefore propose \emph{late activation}: the base model composes the image and hands over to the adapter below a noise level $\tau$, with no retraining and no extra network evaluations. It keeps 96\% of NFT's reward gain with 25\% higher CLIP diversity and 23\% less drift, beats early stopping and velocity or LoRA-weight scaling at matched reward, matches annealed guidance at half its sampling time, and holds across three rewards and four RL methods. Paired with a stronger training tilt, it improves on default NFT in reward and diversity at once, over ten training seeds per arm. Our noise-level attribution also offers a simple diagnostic of where RL tuning gains reward and loses diversity.
\end{abstract}

\section{Introduction}
\label{sec:intro}
Online reinforcement learning (RL) has become a standard way to align text-to-image diffusion and flow models with human preferences and task rewards \cite{black2023ddpo,fan2023dpok,liu2025flowgrpo,xue2025dancegrpo}, and forward-process methods, which regress the velocity on noised rollouts, have made it cheap \cite{zheng2025diffusionnft,xue2025awm,wan2026diffusionart}. Progress, however, is measured almost entirely by reward curves. What these curves hide is variety, the reason users draw several images for one prompt: a model that returns the same image for every seed has lost much of its value as a creative tool, however high it scores.

The loss is severe. On held-out prompts, SD3.5-Medium tuned with DiffusionNFT \cite{zheng2025diffusionnft} keeps only 38\% of the base model's CLIP-space spread, and the images for one prompt converge on a single composition (Figure~\ref{fig:teaser}). Most existing remedies add a diversity term to training and retrain the model \cite{tan2026perceptual,li2026tmpo,passaro2026dfr,fan2025orw}. The closest sampling-time approach, Annealed Importance Guidance (AIG) \cite{jena2024aig}, mixes the base and tuned models along a smooth schedule at two network evaluations per step.

We ask a more basic question: \emph{where} along the sampling path is diversity lost, and does the reward need that loss? Switching the adapter off by noise level on finished checkpoints gives a strikingly asymmetric answer (Sec.~\ref{sec:exp-attribution}). The collapse happens in the first few steps, where the adapter pushes every seed toward the same composition (Figure~\ref{fig:traj}): acting only above $t = 0.85$, it reproduces $97\%$ of NFT's loss of latent diversity. The reward it adds there is largely redundant: acting only below $t = 0.85$, from the base model's composition, it still reaches $79\%$ of the gain. Yet training cannot skip these steps. NFT trained without the reward tilt at high noise falls well short (Sec.~\ref{sec:exp-mechanism}), consistent with a bound that ties the reward signal to the posterior spread of endpoints, widest at high noise. The high-noise steps are where the model learns, not where it needs to act.

This points to a remedy that costs no extra compute: keep the adapter on in training and remove it from the first steps only at sampling. \emph{Late activation} lets the base model compose the image in the first few steps and hands over to the adapter for the rest, a drop-in change to the sampler with one network evaluation per step and no retraining (Sec.~\ref{sec:method}). It also makes a stronger training tilt pay off, restoring the diversity that the tilt costs. Our contributions are:
\begin{itemize}[leftmargin=*,nosep]
\item \textbf{Noise-level attribution.} Switching the adapter off by noise level on finished checkpoints shows that NFT's diversity collapse happens in the first, high-noise steps, while the reward added there is largely redundant (Sec.~\ref{sec:exp-attribution}).
\item \textbf{Late activation}, a training-free sampling schedule that leaves the first steps to the base model, at no extra network evaluations. It keeps $96\%$ of NFT's gain with $25\%$ higher CLIP diversity, beats early stopping and velocity or LoRA-weight scaling at matched reward, matches AIG at half its sampling time, and for the adapters we trained keeps $93$--$99\%$ of the gain across three rewards and four RL methods (Sec.~\ref{sec:exp-frontier}, \ref{sec:exp-across}).
\item \textbf{A train--sample asymmetry.} Training needs the high-noise steps for its reward signal (Sec.~\ref{sec:exp-mechanism}), and an entropy budget shows that the collapse they cause is invisible to latent entropy (Sec.~\ref{sec:analysis}).
\item \textbf{A recipe that beats default NFT.} A stronger tilt ($\beta = 0.5$) with late activation is ahead of default NFT in reward ($+0.11 \pm 0.02$), CLIP and latent diversity and drift, over ten training seeds per arm (Sec.~\ref{sec:exp-recipe}).
\end{itemize}

\section{Related work}
\label{sec:related}
\paragraph{Online RL for diffusion and flow models.} Reverse-process methods use per-step likelihood ratios: DDPO \cite{black2023ddpo}, DPOK \cite{fan2023dpok}, and Flow-GRPO \cite{liu2025flowgrpo} and DanceGRPO \cite{xue2025dancegrpo} for flow models, which Pro-GRPO \cite{ge2026expandprune} makes cheaper by pruning rollouts. Forward-process methods regress on noised rollouts: DiffusionNFT \cite{zheng2025diffusionnft}, advantage-weighted matching \cite{xue2025awm}, GeMPO \cite{ma2026gempo}, centered reward distillation \cite{zhu2026crd} and DiffusionART \cite{wan2026diffusionart}. Several methods treat noise levels unequally in training: MixGRPO \cite{li2025mixgrpo} optimizes only in a sliding window of SDE steps, TempFlow-GRPO \cite{he2025tempflow} branches trajectories for per-step credit and weights the loss by noise level, GRPO-Guard \cite{wang2026grpoguard} equalizes gradients across noise levels against over-optimization, and Yan \etal \cite{yan2026doless} apply RL only in the denoising stages where it helps. We instead gate finished checkpoints at sampling time.

\paragraph{Diversity under reward optimization.} Tan \etal \cite{tan2026perceptual} report that per-step policy entropy stays constant in Flow-GRPO while perceptual diversity collapses, and add a perceptual entropy term. TMPO \cite{li2026tmpo} matches trajectory-level reward distributions, ORW-CFM-W2 \cite{fan2025orw} adds a Wasserstein penalty, DFR \cite{passaro2026dfr} a distribution-dependent reward, DiverseGRPO \cite{liu2026diversegrpo} and DPP-GRPO \cite{kazimi2026dppgrpo} a group-level diversity reward, and D$^2$-Align \cite{chen2026d2align} corrects the reward against preference mode collapse; all modify training. DiverseGRPO also regularizes the high-noise steps more strongly, where our attribution of NFT places much of the latent-diversity loss (Sec.~\ref{sec:exp-attribution}); late activation acts on these steps at sampling time, without retraining. Noise optimization \cite{harrington2026nevertoolate} recovers diversity at sampling time but iteratively optimizes the initial noise of each batch of samples, whereas late activation adds no computation. RLHF also reduces the output diversity of language models \cite{kirk2024rlhf}.

\paragraph{Timestep schedules.} AIG \cite{jena2024aig} is the direct precedent, with DRaFT-1 on SD1.4 and SDXL and two model evaluations per step. It examines LoRA scaling and leaves a Heaviside schedule, which late activation uses, to future work. Hierarchical Reward Fine-tuning \cite{barcelo2024hrf} trains DDPMs on sliding windows of timesteps and attributes collapse to early noisy stages. Interval guidance \cite{kynkaanniemi2024interval} applies classifier-free guidance only in a band of noise levels, since at high noise it reduces diversity. Concurrent PoEM \cite{hamidieh2026poem} also avoids retraining by combining the log-policies of models tuned on other rewards to approximate the RL policy for a new reward, and MapReduce LoRA \cite{chen2026mapreduce} merges LoRA experts tuned on different rewards. We know of no prior work that gates an online-RL-tuned flow model by noise level, either as a sampling schedule or to measure at which noise levels reward is gained and diversity lost.

\paragraph{Noise-level specialization.} Diffusion models settle coarse structure at high noise and detail at low noise, which motivates noise-dependent loss weights \cite{choi2022p2}, expert denoisers for different noise ranges \cite{balaji2022ediffi}, a refiner for the last steps \cite{podell2024sdxl}, and SDEdit's start from a partly noised input \cite{meng2022sdedit}. Late activation splits the path the same way, with the base model composing and the RL adapter refining from the base model's own state at $\tau$. We choose the split point by measuring diversity under gating.

\section{Background}
\label{sec:background}
We use the rectified-flow path $x_t = (1-t)x_0 + t\varepsilon$, with $t = 1$ pure noise \cite{liu2022rectified,lipman2022flow,esser2024sd3}, $v(x_t) \approx \E[\varepsilon - x_0 \mid x_t]$ and $\xhat(x_t) = x_t - t\,v(x_t)$. For reward $R$, fine-tuning toward $p_\eta(x_0) \propto p(x_0) e^{\eta R}$ gives $v_\eta = v - \eta g^\star + O(\eta^2)$ with statewise tilt $g^\star(x_t) = \tfrac{1}{t}\Cov(R, x_0 \mid x_t) = \tfrac{t}{1-t}\nabla V_t(x_t)$, where $V_t(x) = \E[R \mid x_t = x]$ \cite{potaptchik2025tilt,dhariwal2021guidance}.

NFT \cite{zheng2025diffusionnft} trains on forward-noised rollout endpoints with weight $r \in [0,1]$ from the clipped advantage and implicit policies $v^\pm = v_{\text{old}} \pm \beta(v_\theta - v_{\text{old}})$, minimizing $\E[r\|v^+ - u\|^2 + (1-r)\|v^- - u\|^2]$ with $u = \varepsilon - x_0$. With $a = 2r - 1$, its pointwise minimizer (ignoring branch normalization) is
\begin{equation}
  v^\star = v_{\text{old}} - \tfrac{1}{\beta t}\big(\Cov(a, x_0 \mid x_t) + \E[a \mid x_t]\, e(x_t)\big),
  \label{eq:nft}
\end{equation}
with $e = \E[x_0 \mid x_t] - \xhat^{\text{old}}(x_t)$, the consistency gap between the old policy and its own endpoints. NFT's $\beta$ is a hyperparameter and not the tilt strength $\eta$ above. In this idealized minimizer the displacement from $v_{\text{old}}$ scales with $1/\beta$, so lowering $\beta$ gives a stronger tilt. ART \cite{wan2026diffusionart} regresses toward $v_{\text{old}}(x_t) - G(c)$ at visited ODE states, where $G(c)$ is the normalized group covariance of rewards and endpoints for prompt $c$.

\section{Late activation}
\label{sec:method}
Late activation lets the base model compose the image and the RL-tuned adapter refine it. Given a trained adapter with velocity $v_\theta$ and the base velocity $v_{\text{base}}$, it samples with
\begin{equation}
  \tilde v(x, t) = \begin{cases} v_{\text{base}}(x, t) & t > \tau,\\ v_\theta(x, t) & t \le \tau. \end{cases}
  \label{eq:late}
\end{equation}
The single parameter $\tau$ decides how much of the path the base model keeps. With the adapter on only in a band $[t_{\text{lo}}, t_{\text{hi}}]$ instead, the same gate becomes an \emph{attribution}, which measures how a fixed checkpoint's samples change when the adapter acts only there. We use it to locate where reward is gained and diversity lost (Sec.~\ref{sec:exp-attribution}).

\begin{figure*}[t]
  \centering
  \includegraphics[width=\linewidth]{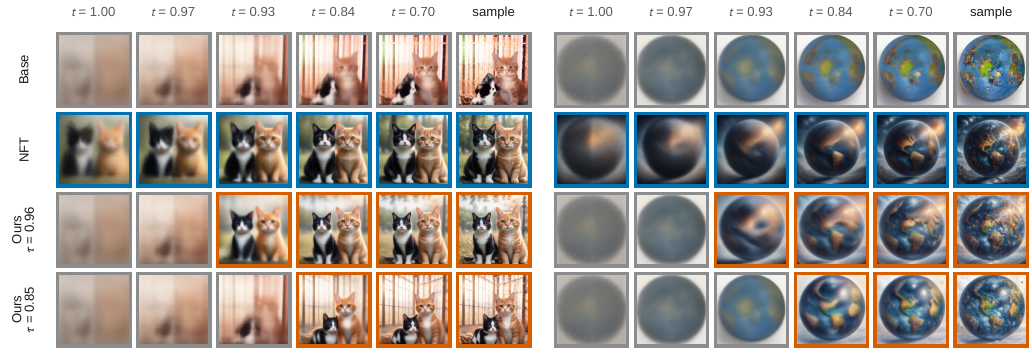}
  \caption{Endpoint predictions $\hat x_0 = x_t - t\,v(x_t, t)$ along the 40-step path from the same noise, for one seed of each prompt in Figure~\ref{fig:teaser} (paper-scale NFT, 500 rollouts). The frame shows which model made each prediction: the base model (gray), or the adapter on the full path (blue) or under late activation (orange). At $t = 1$, NFT's prediction already shows the layout of its final sample, while the base model's is a blur. With $\tau = 0.96$ the adapter's first prediction ($t = 0.93$) puts the cats in NFT's layout but keeps the light background of the base model's sphere. With $\tau = 0.85$ the layout is already visible in the base model's prediction when the adapter takes over, and the final sample keeps it.}
  \label{fig:traj}
\end{figure*}

\paragraph{Why it preserves diversity.} Figure~\ref{fig:traj} follows the endpoint prediction $\hat x_0 = x_t - t\,v(x_t, t)$ along the path. At $t = 1$ the state $x_1 = \varepsilon$ carries no information about $x_0$, so the ideal prediction is the same for every seed: $\E[x_0]$ for the base model, an average over its compositions that looks like a blur, and $\E_{p_\eta}[x_0]$ for the tilted model, which looks like one composition when the tilt concentrates on it. Indeed, NFT's first prediction already shows the layout of its final sample and is nearly the same for every seed, for all six rendered prompts (supplement). Each Euler step moves $x_t$ toward the current prediction, $x_{t-\Delta} = (1 - \Delta/t)\,x_t + (\Delta/t)\,\xhat$, so a prediction shared by all seeds shrinks their differences equally under both models. What differs is its content (supplement): NFT's adds one layout to every state, which later predictions read and keep; the base model's blur adds little, so each seed's own noise still decides its composition. Late activation leaves these first predictions to the base model, so each seed keeps its own composition, and the adapter refines from the base model's state, where most of the reward can still be earned (Sec.~\ref{sec:exp-attribution}); Figure~\ref{fig:teaser} (top right) shows this on a 1-d toy.

\paragraph{No extra sampling cost.} Each step needs one forward pass, with the adapter disabled above $\tau$, so the number of network evaluations is unchanged. Swapping in merged weights at $\tau$ gives the same scores at the speed of the merged tuned model (608 \vs 607\,ms per image on an H100; supplement), whereas velocity scaling and AIG need two passes per step wherever their weight is neither 0 nor 1 ($2.3\times$ the time). Scaling the LoRA weights, $\theta_{\text{base}} + s\,\Delta\theta$, also needs one pass but gives lower diversity at matched reward (Sec.~\ref{sec:exp-frontier}). Because $\tau$ is set at sampling, the trade-off can change per request without touching the checkpoint, and a fully fine-tuned model works too, with both sets of weights in memory as for AIG but still one pass per step and one switch per sample.

\paragraph{Implementation.} The gate wraps the network call and changes neither the checkpoint nor the sampler: above $\tau$ it evaluates the network with the adapter disabled. Because $\tau$ is a noise level and not a step index, it means the same for any number of steps; on our 40-step grid with shift 3, $\tau = 0.98$, $0.96$, $0.93$ and $0.85$ leave the first 3, 5, 8 and 14 steps to the base model. The velocity in \eqref{eq:late} jumps at $\tau$ but the state does not, and a linear ramp over $[0.93, 0.99]$ gives nearly the same result as $\tau = 0.96$ (Sec.~\ref{sec:exp-frontier}).

\section{Latent entropy along the path}
\label{sec:analysis}
Is the collapse visible to latent entropy, the quantity an entropy regularizer would act on? Its mixing part over $K$ compositions is at most $\log K$ nats, while scaling all $d = 65{,}536$ latent dimensions by $1\%$ changes its local-volume part by about $650$ nats. To locate entropy changes along the path, the continuity equation gives $\tfrac{d}{dt}H(p_t) = \E_{p_t}[\nabla\!\cdot v]$, which splits the effect of any displacement of the velocity field.

\begin{proposition}[Entropy budget]
\label{prop:entropy}
Let $v$ and $v' = v - D$ transport the same $p_1$ to $p_0$ and $p'_0$, with marginals $p_t$ and $p'_t$. Then
\begin{equation}
  H(p'_0) - H(p_0) = \int_0^1 \E_{p'_t}[\nabla\!\cdot D]\, dt - \int_0^1 (\E_{p'_t} - \E_{p_t})[\nabla\!\cdot v]\, dt.
  \label{eq:entropy}
\end{equation}
\end{proposition}
Integrating the continuity identity for both fields and subtracting gives \eqref{eq:entropy}, which we use to locate entropy changes. The naive expectation comes from a single mode. For the exact tilt $D = \eta g^\star$, the direct term is $\eta\int_0^1 \tfrac{t}{1-t}\E_{p_t}[\Delta V_t]\,dt$ to first order, and with a reward concave around the mode, the direct entropy paid per unit of direct reward grows without bound as $t \to 1$ ($2$ at $t = 0.5$, $33$ at $0.85$, $577$ at $0.96$ for a Gaussian; supplement). If the collapse were a loss of latent entropy, it would thus show up at high noise.

\paragraph{Measurement.} With $D = v_{\text{base}} - v_\theta$, we estimate $\E_{p'_t}[\nabla\!\cdot D]$ at each of the 40 sampling steps on the tuned path, with two Rademacher probes and central differences ($\epsilon = 0.05$), over 32 held-out prompts $\times$ 4 seeds, and $\E[\nabla\!\cdot v]$ on both paths from the same noise, which gives the total change in \eqref{eq:entropy}. Direct terms have standard errors below 5\%. The share of NFT's total below $t = 0.5$ is $92\%$ under halved or doubled $\epsilon$, eight probes and 80 steps (supplement).

\begin{figure}[t]
  \centering
  \includegraphics[width=\linewidth]{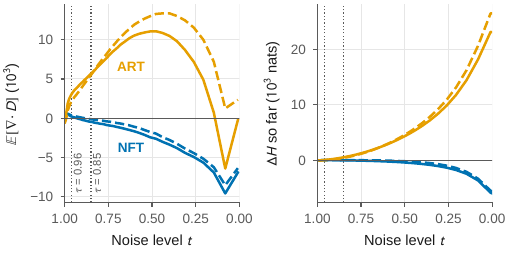}
  \caption{Latent entropy by noise level, paper-scale NFT and ART at 500 rollouts, two seeds each (solid, dashed). Left: direct term of \eqref{eq:entropy}. Right: total entropy change accumulated from $t = 1$.}
  \label{fig:div}
\end{figure}
It does not (Figure~\ref{fig:div}). NFT lowers latent entropy almost entirely at low noise: at least $84\%$ of its direct term and $92\%$ of its total change lie below $t = 0.5$, and above $t = 0.85$ the direct term is slightly positive. ART even raises latent entropy, by $23$k--$26$k nats, yet has the lower CLIP diversity of the two ($0.084$ \vs $0.109$). The high-noise diversity cost of Sec.~\ref{sec:exp-attribution} does not appear as a loss of latent entropy.

The entropy NFT and ART change is thus mostly local volume, the fine detail NFT sharpens at low noise and ART coarsens; the high-noise adapter chooses the composition (Figure~\ref{fig:traj}), worth at most $\log K$ nats. The collapse that late activation undoes is a loss of compositions: sample-level diversity measures it and marginal latent entropy does not, like the per-step policy entropy of Tan \etal \cite{tan2026perceptual}, so a latent-entropy regularizer would miss it.

\section{Experiments}
\label{sec:exp}
We locate where NFT gains reward and loses diversity (Sec.~\ref{sec:exp-attribution}), compare late activation with other trade-offs across rewards and methods (Secs.~\ref{sec:exp-frontier}, \ref{sec:exp-across}), show why the adapter must stay on in training (Sec.~\ref{sec:exp-mechanism}), and combine the two into a recipe that beats default NFT (Sec.~\ref{sec:exp-recipe}).

\paragraph{Protocol.} We tune LoRA adapters \cite{hu2022lora} (rank 32, $\alpha = 64$) of SD3.5-Medium at $512^2$ without CFG, with 10-step rollouts. \emph{Paper scale} uses NFT's 1,152 samples per rollout (as 64 prompts $\times$ 18 rather than its $48 \times 24$) for 500 rollouts on four GPUs; \emph{small} is $16 \times 12$ on one GPU for up to 300 rollouts. NFT uses its published $\beta = 1$ (PickScore, HPSv2.1) or $0.1$ (OCR), learning rate $3\times10^{-4}$ and evaluation EMA, verified against the public code; Sec.~\ref{sec:exp-recipe} also sweeps $\beta$. ART makes two updates per rollout, at $3\times10^{-4}$ at paper scale and $1.5\times10^{-4}$ at small scale. Held-out results sample 4 seeds for each of 256 test prompts (a fixed random subset of the PickScore test split, OCR's for OCR) with a 40-step ODE from noise shared by all checkpoints, and report PickScore \cite{kirstain2023pickapic} gain over the base model, HPSv2.1 \cite{wu2023hpsv2}, CLIPScore \cite{hessel2021clipscore}, latent diversity (mean pairwise RMS distance of the final latents), CLIP diversity (mean pairwise cosine distance of CLIP ViT-L/14 image embeddings \cite{radford2021clip}), and same-noise drift from the base model (RMS latent distance to the base model's sample from the same noise). With 16 seeds we also report DINO diversity, the same distance on DINO ViT-B/16 embeddings \cite{caron2021dino}, and the Vendi score \cite{friedman2023vendi} of both embeddings, the effective number of distinct images (1 to 16).

\paragraph{Variation across training runs.} The effects of late activation on diversity, measured on the same checkpoints, are far larger than the variation across training runs. Runs on different clusters diverge by the second rollout, so we never mix clusters in a table (supplement). Ten NFT seeds on one cluster have a reward SD of $0.058$, so ten seeds per arm detect a lead of about $+0.07$ at $80\%$ power, and the ten-seed comparison of Sec.~\ref{sec:exp-recipe} is our confirmatory test. At paper scale, with two seeds per arm, we report whether a difference has the same sign on both seeds. Table~\ref{tab:attr} uses three NFT seeds, all other paper-scale results seeds 42 and 43. Unless stated otherwise, $\pm$ is a standard error across training seeds, of a mean or of a difference between arms.

\subsection{Attribution}
\label{sec:exp-attribution}
\begin{table}[t]
  \centering\footnotesize\setlength{\tabcolsep}{3.5pt}
  \caption{NFT at paper scale after 500 rollouts, by where the adapter acts (three seeds, same checkpoints, no training). $\Delta$Pick: PickScore gain over the base model; HPS: HPSv2.1; CLIP: CLIPScore.}
  \label{tab:attr}
  \adjustbox{max width=\linewidth}{\begin{tabular}{lrrrrrr}
\toprule
Adapter on & $\Delta$Pick & HPS & CLIP & Div.\ lat. & Div.\ CLIP & Drift \\
\midrule
Base model & 0.00 & 0.209 & 23.74 & 1.073 & 0.278 & 0.000 \\
\midrule
Full path & 3.66 & 0.331 & 27.50 & 0.738 & 0.106 & 0.807 \\
$t \le 0.98$ & 3.61 & 0.330 & 27.51 & 0.836 & 0.121 & 0.694 \\
$t \le 0.96$ & 3.54 & 0.328 & 27.54 & 0.892 & 0.133 & 0.623 \\
$t \le 0.93$ & 3.36 & 0.322 & 27.55 & 0.951 & 0.152 & 0.533 \\
$t \le 0.90$ & 3.22 & 0.317 & 27.41 & 0.978 & 0.165 & 0.480 \\
$t \le 0.85$ & 2.88 & 0.306 & 27.26 & 1.016 & 0.192 & 0.384 \\
$t \le 0.70$ & 1.88 & 0.272 & 26.41 & 1.056 & 0.249 & 0.204 \\
$t \le 0.50$ & 0.85 & 0.237 & 25.07 & 1.067 & 0.277 & 0.089 \\
$t \ge 0.50$ & 3.50 & 0.327 & 27.47 & 0.739 & 0.115 & 0.797 \\
$t \ge 0.70$ & 3.23 & 0.319 & 27.41 & 0.741 & 0.130 & 0.781 \\
$t \ge 0.85$ & 2.62 & 0.299 & 27.14 & 0.749 & 0.166 & 0.743 \\
\bottomrule
\end{tabular}
}
\end{table}
Table~\ref{tab:attr} shows that reward and diversity are earned and lost in different places. Switching the adapter off changes every later state, so a band's effect includes how the rest of the path responds. Reward is largely redundant across bands: the adapter alone above $t = 0.85$ reaches $+2.62$ and alone below it $+2.88$, together $150\%$ of the $+3.66$ on the whole path, so either band delivers most of the gain. The diversity losses instead nearly add up ($114\%$ latent, $115\%$ CLIP), so each band causes its own part. The high-noise band is where compositions collapse (Figure~\ref{fig:traj}): alone it reproduces $97\%$ of the latent-diversity loss, and switching it off recovers $83\%$. Because the reward does not need these steps, switching off only the first 5 ($\tau = 0.96$) recovers $46\%$ of the latent-diversity loss ($+21\%$ over NFT) and $23\%$ of the drift for $3.5\%$ of the gain.

Perceptual diversity is lost in both bands. The adapter alone below $t = 0.85$ leaves latent diversity near the base model's ($1.016$ \vs $1.073$) but lowers CLIP diversity from $0.278$ to $0.192$: it makes the images of a prompt look alike without collapsing their compositions. Late activation acts on the high-noise part: $\tau = 0.96$ raises CLIP diversity by $25\%$ over NFT ($16\%$ of the loss) and $\tau = 0.85$ by $81\%$ (half of the loss, for $21\%$ of the gain), and $\tau = 0.96$ removes about half of NFT's drift at the scale of objects and layout ($14$--$15\%$ of the fine drift; supplement).

\subsection{Late activation against other trade-offs}
\label{sec:exp-frontier}
\begin{figure*}[t]
  \centering
  \includegraphics[width=\linewidth]{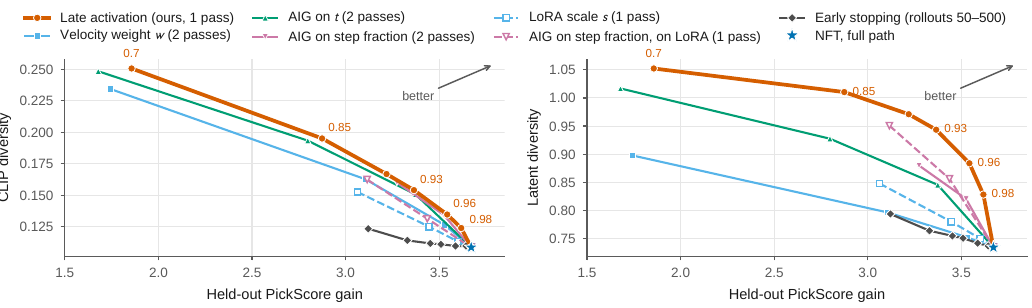}
  \caption{Held-out PickScore gain (horizontal) against CLIP diversity (left) and latent diversity (right) on paper-scale NFT, two seeds. Each inference schedule acts on the same final adapter (star); dashed lines scale the LoRA weights instead of the velocity, in one pass; early stopping is the training path. Numbers next to the late-activation points are $\tau$. Up and to the right is better.}
  \label{fig:frontier}
\end{figure*}
Late activation gives the best trade-off on the same adapter (Figure~\ref{fig:frontier}), and the attribution explains why. Early stopping, velocity scaling and LoRA-weight scaling weaken the adapter at every noise level: they give up reward at low noise, where it costs little diversity, and keep part of the high-noise adapter that causes the collapse. Late activation gives up only the high-noise steps. At the same reward as velocity weight $0.75$ and as early stopping at rollout 200 ($+3.51$ to $+3.54$), $\tau = 0.96$ has CLIP diversity $0.135$ \vs $0.127$ and $0.111$, latent diversity $0.884$ \vs $0.752$ and $0.751$, and less drift (paired intervals: supplement). Early stopping fares worst because the collapse comes early in training: after 50 of 500 rollouts, NFT has $85\%$ of its final gain but already $91\%$ of its CLIP-diversity loss (supplement).

AIG, which weakens the adapter smoothly toward high noise, comes closest. Its weight $(1-t)^p$ depends on how $t$ is defined, and the supplement tabulates both definitions. With $t$ as the fraction of sampling steps (AIG-u), $p = 0.25$ matches $\tau = 0.96$ in reward and perceptual diversity, while late activation has higher latent diversity ($0.884$ \vs $0.821$), less drift and about half the sampling time; with $t$ as our noise level, $\tau = 0.93$ is ahead of $p = 0.25$ at the same reward. A linear ramp of the adapter weight from 1 at $t = 0.93$ to 0 at $0.99$ lands next to $\tau = 0.96$: what matters is which steps the adapter skips, not the shape of the switch.

\paragraph{One pass per step.} Scaling the LoRA weights, $\theta_{\text{base}} + s\,\Delta\theta$, also needs one pass but gives lower diversity at matched reward (dashed in Figure~\ref{fig:frontier}). A constant $s = 0.9$ and the AIG-u schedule on $s$ both stay below late activation in reward and diversity, with the same sign on both seeds, and AIG-u on $s$ also trails $\tau = 0.96$ on all five measures with 16 samples per prompt (Table~\ref{tab:s16}). Only a ramp of $s$ from 1 at $t = 0.93$ to 0 at $0.99$, a smoothed late activation, comes close: what matters is where the adapter acts.

\begin{table}[t]
  \centering\footnotesize\setlength{\tabcolsep}{2.4pt}
  \caption{Perceptual diversity with 16 seeds for each of the first 64 held-out prompts, paper-scale NFT after 500 rollouts, two seeds. The middle block has about the same reward; bold: highest diversity in it. Passes: network evaluations per step. Vendi ranges over $[1, 16]$; all schedules in the supplement.}
  \label{tab:s16}
  \adjustbox{max width=\linewidth}{\begin{tabular}{lcrrrrrr}
\toprule
 & & & \multicolumn{3}{c}{Diversity} & \multicolumn{2}{c}{Vendi} \\
\cmidrule(lr){4-6} \cmidrule(lr){7-8}
Sampling & Passes & $\Delta$Pick & Lat. & CLIP & DINO & CLIP & DINO \\
\midrule
Base model & 1 & 0.00 & 1.073 & 0.275 & 0.586 & 3.45 & 8.24 \\
NFT, full path & 1 & 3.38 & 0.729 & 0.097 & 0.185 & 1.70 & 2.48 \\
\midrule
Ours, $\tau = 0.96$ & 1 & 3.22 & \textbf{0.881} & \textbf{0.123} & \textbf{0.243} & \textbf{1.90} & 3.04 \\
AIG-u, $p = 0.25$ & 2 & 3.20 & 0.817 & \textbf{0.123} & 0.241 & \textbf{1.90} & \textbf{3.05} \\
Velocity weight $0.75$ & 2 & 3.23 & 0.748 & 0.115 & 0.218 & 1.84 & 2.81 \\
LoRA scale $0.75$ & 1 & 3.13 & 0.774 & 0.109 & 0.212 & 1.80 & 2.74 \\
AIG-u on LoRA, $p = 0.25$ & 1 & 3.11 & 0.847 & 0.119 & 0.232 & 1.87 & 2.94 \\
\midrule
Ours, $\tau = 0.85$ & 1 & 2.56 & 1.009 & 0.182 & 0.359 & 2.45 & 4.48 \\
\bottomrule
\end{tabular}
}
\end{table}
\paragraph{Sixteen samples per prompt.} Four samples cap Vendi at 4, so we re-evaluated the main schedules with 16 seeds per prompt, and the picture holds (Table~\ref{tab:s16}): $\tau = 0.96$ keeps $95\%$ of the gain and raises the four perceptual measures by $12$--$31\%$ over NFT, and $\tau = 0.85$ by $44$--$94\%$ at $76\%$ of the gain. Paired over prompts, $\tau = 0.96$ is ahead of velocity weight $0.75$ at the same reward on all five diversity measures and matches AIG-u on the perceptual ones.

The gains are broad, not driven by a few prompts. NFT lowers DINO Vendi on every prompt, while $\tau = 0.96$ raises it above NFT's on 64 and 62 of the 64 prompts for the two seeds, each prompt keeping a median of $95$--$96\%$ of its gain, and prompts with fewer than two effective images fall from 15 and 11 to 4 and 5, and to none at $\tau = 0.85$, as for the base model (supplement).

\subsection{Across rewards and methods}
\label{sec:exp-across}
\begin{table}[t]
  \centering\footnotesize\setlength{\tabcolsep}{2.2pt}
  \caption{Late activation against the full path: share of the reward gain over the base model that is kept, and change in diversity and drift relative to the full path. Gain is on the training reward; diversity is CLIP, except $^\dagger$latent (OCR, evaluated without a CLIP head or base latents; its two seeds differ widely). $^\ddagger$The adapter released by Flow-GRPO's authors, trained and sampled with CFG 4.5, against the base model with the same guidance.}
  \label{tab:across}
  \adjustbox{max width=\linewidth}{\begin{tabular}{lcrrrrrr}
\toprule
 & & \multicolumn{3}{c}{$t \le 0.96$} & \multicolumn{3}{c}{$t \le 0.93$} \\
\cmidrule(lr){3-5} \cmidrule(lr){6-8}
Method, reward, scale & $n$ & Gain & Div. & Drift & Gain & Div. & Drift \\
\midrule
NFT, PickScore, paper & 3 & 96\% & $+25\%$ & $-23\%$ & 92\% & $+42\%$ & $-34\%$ \\
NFT, PickScore, small & 3 & 95\% & $+27\%$ & $-26\%$ & 90\% & $+42\%$ & $-38\%$ \\
NFT, HPSv2.1, small & 2 & 95\% & $+30\%$ & $-22\%$ & 90\% & $+48\%$ & $-34\%$ \\
NFT, OCR, small$^\dagger$ & 2 & 99\% & $+42\%$ & -- & 97\% & $+52\%$ & -- \\
ART, PickScore, paper & 2 & 99\% & $+22\%$ & $-16\%$ & 97\% & $+41\%$ & $-25\%$ \\
Renoised ART, paper & 2 & 99\% & $+18\%$ & $-15\%$ & 97\% & $+32\%$ & $-24\%$ \\
Flow-GRPO-Fast, small & 1 & 93\% & $+21\%$ & $-26\%$ & 85\% & $+36\%$ & $-39\%$ \\
Flow-GRPO, released$^\ddagger$ & 1 & 81\% & $+20\%$ & $-36\%$ & 64\% & $+30\%$ & $-54\%$ \\
\bottomrule
\end{tabular}
}
\end{table}
Late activation transfers across rewards and methods (Table~\ref{tab:across}): for every one we tried, it keeps most of the gain and raises diversity. Its reward cost is smaller for methods that gain less at high noise. ART's adapter alone above $t = 0.85$ reaches $+1.74$, against $+2.62$ for NFT, and ART keeps at least $97\%$ of its gain for $\tau \ge 0.93$, so group targets appear to act less at high noise than per-sample ones. OCR keeps $99\%$ at $\tau = 0.96$. Flow-GRPO-Fast and the adapter released by Flow-GRPO's authors, trained with guidance, rely more on the first steps and call for a higher $\tau$: at $\tau = 0.98$ the released adapter keeps $92\%$ of its gain, recovers $21\%$ of the CLIP-diversity loss and removes $21\%$ of the drift. With CFG at sampling, $\tau = 0.96$ keeps all of NFT's gain over the guided base model and recovers $20\%$ of the CLIP-diversity loss (supplement).

\subsection{Where NFT receives its reward signal}
\label{sec:exp-mechanism}
\begin{figure}[t]
  \centering
  \includegraphics[width=\linewidth]{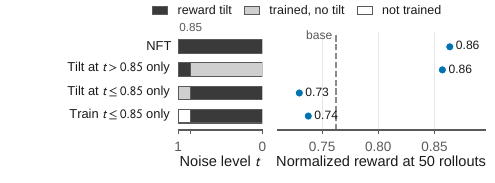}
  \caption{Where the reward signal enters NFT. Training variants at 50 rollouts (small scale, H100), evaluated with 10 steps and the adapter as trained; NFT and the interval run have two seeds, the others one. Bars: where along $t$ the loss applies the reward tilt, trains without it, or does not train (the interval run also limits the adapter to $t \le 0.85$ in rollouts). Tilt above $t = 0.85$ alone nearly matches NFT; tilt below it alone ends below the base model.}
  \label{fig:mech}
\end{figure}
Why not remove the high-noise steps in training as well? Because that is where NFT receives its reward signal (Figure~\ref{fig:mech}). NFT limited to $[0, 0.85]$ in rollouts and training ends \emph{below} the base model, with gradients 8--250 times larger than NFT's, and a lower learning rate does not help. Training every state but removing the reward tilt above $t = 0.85$ also ends well below NFT ($0.73$ \vs $0.86$), while the tilt above $t = 0.85$ alone nearly matches it (both $0.86$).

This agrees with a bound, for any Lipschitz reward, of the statewise tilt by the posterior spread of $x_0$, which shrinks at low noise (supplement), and with NFT's report that stability improves with more weight at large $t$. The signal also reaches low noise through the shared LoRA: the run with tilt only above $t = 0.85$, used only below it, reaches $+1.74$ at 50 rollouts (NFT $+1.98$), although those states had zero advantage weight. High noise is thus where training needs the adapter and sampling is better without it; late activation serves both. More interval variants are in the supplement.

\subsection{A stronger training tilt with late activation}
\label{sec:exp-recipe}
\begin{table}[t]
  \centering\footnotesize\setlength{\tabcolsep}{2.0pt}
  \caption{NFT at four values of $\beta$, with and without late activation. Small scale, 300 rollouts, one cluster (B200, not comparable with the other tables). Late activation acts on the same checkpoints as the full-path row above it; $\tau = 0.93$ and $0.85$ in the supplement.}
  \label{tab:recipe}
  \adjustbox{max width=\linewidth}{\begin{tabular}{llcrrrrrr}
\toprule
 & Sampling & $n$ & $\Delta$Pick & HPS & CLIP & Div. lat. & Div. CLIP & Drift \\
\midrule
$\beta = 1$ & Full path & 4 & 3.238 & 0.327 & 26.97 & 0.765 & 0.118 & 0.802 \\
 & $\tau = 0.98$ & 4 & 3.184 & 0.325 & 27.03 & 0.876 & 0.135 & 0.676 \\
 & $\tau = 0.96$ & 4 & 3.088 & 0.322 & 27.00 & 0.937 & 0.150 & 0.600 \\
$\beta = 0.5$ & Full path & 4 & 3.414 & 0.327 & 27.08 & 0.731 & 0.107 & 0.825 \\
 & $\tau = 0.98$ & 4 & 3.387 & 0.326 & 27.14 & 0.827 & 0.121 & 0.709 \\
 & $\tau = 0.96$ & 4 & 3.317 & 0.323 & 27.18 & 0.889 & 0.135 & 0.637 \\
$\beta = 0.25$ & Full path & 2 & 3.298 & 0.328 & 26.85 & 0.739 & 0.101 & 0.874 \\
 & $\tau = 0.98$ & 2 & 3.271 & 0.328 & 26.90 & 0.836 & 0.115 & 0.772 \\
 & $\tau = 0.96$ & 2 & 3.211 & 0.326 & 26.96 & 0.902 & 0.129 & 0.709 \\
$\beta = 2$ & Full path & 2 & 3.095 & 0.322 & 26.99 & 0.768 & 0.132 & 0.755 \\
\bottomrule
\end{tabular}
}
\end{table}
\begin{figure}[t]
  \centering
  \includegraphics[width=\linewidth]{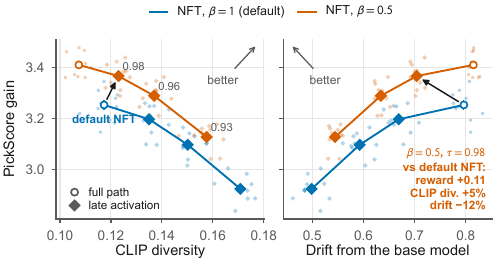}
  \caption{NFT at $\beta = 1$ (default) and $0.5$, each on its full path (open circles) and with late activation at $\tau = 0.98$, $0.96$ and $0.93$ on the same checkpoints (diamonds): means over ten training seeds per arm with standard errors; faint points are single seeds. Small scale, 300 rollouts, H100 cluster (Table~\ref{tab:recipe}: four B200 seeds, other $\beta$). At each $\tau$, late activation raises CLIP diversity by the same share at both $\beta$ and costs $\beta = 0.5$ a similar or smaller reward, so its curve lies above the default's (Sec.~\ref{sec:exp-recipe}). Arrows: default NFT to $\beta = 0.5$ with $\tau = 0.98$, ahead on all three axes.}
  \label{fig:recipe}
\end{figure}
The mechanism suggests a division of labor: a stronger training tilt to raise reward, and late activation to undo the collapse that comes with it. Lowering NFT's $\beta$ in \eqref{eq:nft} to $0.5$ raises reward by $+0.16 \pm 0.02$ at 300 rollouts (ten seeds) and lowers CLIP diversity by 9\%. It is the best of the four values in Table~\ref{tab:recipe}, and since it is already a tuned NFT, we compare against both settings.

The two combine because late activation acts the same way at both $\beta$ (Figure~\ref{fig:recipe}). On the same checkpoints it raises CLIP diversity by the same share (from $+15\%$ at $\tau = 0.98$ to $+46\%$ at $0.93$) and costs $\beta = 0.5$ a similar or smaller reward (paired over seeds, \eg $0.121 \pm 0.006$ \vs $0.157 \pm 0.007$ at $\tau = 0.96$). The stronger tilt's extra reward is thus not earned in the steps late activation removes, and the trade-off moves toward higher reward: at similar CLIP diversity, $\beta = 0.5$ with $\tau = 0.96$ has $0.09 \pm 0.02$ more reward than $\beta = 1$ with $\tau = 0.98$. Against default NFT (ten seeds per arm), $\beta = 0.5$ with $\tau = 0.98$ is ahead in reward ($+0.11 \pm 0.02$, 4.6 standard errors), CLIP diversity ($+5\%$), latent diversity ($+9\%$) and drift ($-12\%$) at equal training and sampling cost, and with $\tau = 0.96$ it matches the reward ($+0.04 \pm 0.03$) with $17\%$ higher CLIP and latent diversity and $20\%$ less drift. The B200 seeds of Table~\ref{tab:recipe} agree.

The result holds at paper scale and for another reward. At paper scale (two seeds, rollout 300), $\beta = 0.5$ with $\tau = 0.98$ reaches $+3.70$, level with NFT after 500 rollouts ($+3.67$), with $4$--$7\%$ higher CLIP, DINO and latent diversity and $5\%$ less drift on both seeds, and AIG-u retuned to the same rewards has lower diversity at about twice the sampling time. With HPSv2.1 as the training reward (two seeds per arm), $\tau = 0.98$ again has higher reward than default NFT, and $\tau = 0.96$ matches it with $14\%$ higher CLIP diversity and $18\%$ less drift (supplement). Gating the rollouts in training instead does not reach late activation (supplement).

\section{Discussion}
\label{sec:discussion}
\paragraph{Why the first steps.} At high noise the state says little about the final image, so the model predicts close to its prior mean. RL tuning pulls that mean toward a single high-reward composition, and each Euler step adds the same pull to every trajectory (Sec.~\ref{sec:method}). The adapter's first steps therefore fix one layout for all seeds, which accounts for most of the latent-diversity loss and the coarse drift (Sec.~\ref{sec:exp-attribution}). The reward does not need this. From the base model's composition, the adapter below $t = 0.85$ still reaches most of the gain, which suggests that the reward favors properties that many compositions can share. Training is the opposite: its reward signal is strongest at high noise, and NFT trained without the tilt there falls short (Sec.~\ref{sec:exp-mechanism}); fine-tuning a trained adapter only below $\tau$ even degrades it (supplement). The adapter thus learns at high noise what it should apply only at lower noise; late activation decouples the two.

\paragraph{Attribution as a diagnostic.} It needs only held-out evaluations of a finished checkpoint, yet answers what reward curves cannot: where a method earns its reward, where it loses diversity, and what a sampling-time schedule can win back. It also separates methods with similar scores: ART earns far less of its gain at high noise than NFT (Sec.~\ref{sec:exp-across}).

\paragraph{Choosing $\tau$.} Late activation has a single knob, and it is cheap to set: each held-out evaluation costs 15--20 GPU-minutes, against about two days on four GPUs to train a paper-scale checkpoint. A simple rule fixes the share of the gain one is willing to give up and takes the lowest $\tau$ on a coarse grid that stays within it. At $5\%$ it selects $\tau = 0.96$ for NFT on PickScore and HPSv2.1, $0.93$ for OCR and both ART variants, above $0.96$ for Flow-GRPO-Fast and above $0.98$ for the released Flow-GRPO adapter (Table~\ref{tab:across}). For more variety, $\tau = 0.85$ recovers a third to a half of NFT's perceptual loss for a fifth to a quarter of the gain. A per-prompt $\tau$ chosen on other seeds gains $3$--$6\%$ CLIP diversity at matched reward; simple signals miss it (supplement).

\paragraph{Complementary to training-side remedies.} These change what the adapter learns, via diversity rewards \cite{liu2026diversegrpo,kazimi2026dppgrpo} or distribution-level regularizers \cite{fan2025orw,li2026tmpo}; noise optimization \cite{harrington2026nevertoolate} changes where sampling starts, and late activation where the adapter acts. Needing only the adapter and its base model, it stacks with any of them.

\paragraph{Limitations.} Our confirmatory test is the ten-seed comparison of Sec.~\ref{sec:exp-recipe}; other comparisons use two training seeds at paper scale (three for the attribution), one for Flow-GRPO-Fast and one or two for the training variants of Sec.~\ref{sec:exp-mechanism}. Most diversity numbers use 4 seeds per prompt, checked with 16 on one method and 64 prompts, and $\beta = 0.5$ is the best of four values. All adapters share one base model (SD3.5-Medium), one resolution and no CFG, as in NFT's PickScore recipe; other base models such as FLUX remain to be tested, and the adapter trained with guidance, Flow-GRPO's released one, calls for a higher $\tau$. Under every schedule we tested, recovering the perceptual diversity that remains costs reward; closing that gap calls for a training-side remedy that delivers the reward signal at high noise differently. On PickScore-tuned NFT, HPSv2.1 keeps about as much of its gain as PickScore ($97\%$ at $\tau = 0.96$, $80\%$ at $0.85$). Our rewards are learned or task models, and a user study would complement them. Two joint training and sampling schedules did not improve on the recipe (supplement).

\section{Conclusion}
Much of the diversity that RL tuning takes from flow models is lost for nothing. Its first, high-noise steps push every seed toward one composition, a loss the reward does not need, yet training needs these steps for its reward signal. Late activation resolves this tension at sampling time: the base model composes and the adapter refines, keeping nearly all of the reward gain at no extra cost. It beats other ways of weakening the adapter at matched reward and, with a stronger tilt, default NFT in reward and diversity. Since where a tuned model acts matters as much as what it learns, we suggest alignment methods report held-out diversity, seed variation and noise-level attribution.

\clearpage
\section*{LLM Usage Statement}
\small
This manuscript was originally drafted by the authors. We used GPT-6 to assist with code modification and language polishing. Its role was limited to supporting code implementation and refining the presentation of existing text; all scientific content, including the research ideas, system design, experiments, and analysis, was developed entirely by the authors. We have verified the correctness of all modified code and edited text and remain fully responsible for the work.
\normalsize

{\small
\bibliographystyle{ieeenat_fullname}
\bibliography{references}

@article{ma2026gempo,
  title = {{GeMPO: Generalized Measure Matching for Online Diffusion Reinforcement Learning}},
  author = {Haitong Ma and Chenxiao Gao and Tianyi Chen and Na Li and Bo Dai},
  journal = {arXiv preprint arXiv:2603.10250},
  year = {2026},
  eprint = {2603.10250},
  archivePrefix = {arXiv}
}

@article{zheng2025diffusionnft,
  title = {{DiffusionNFT: Online Diffusion Reinforcement with Forward Process}},
  author = {Kaiwen Zheng and Huayu Chen and Haotian Ye and Haoxiang Wang and Qinsheng Zhang and Kai Jiang and Hang Su and Stefano Ermon and Jun Zhu and Ming-Yu Liu},
  journal = {arXiv preprint arXiv:2509.16117},
  year = {2025},
  eprint = {2509.16117},
  archivePrefix = {arXiv}
}

@article{wan2026diffusionart,
  title = {{DiffusionART: Efficient, Stable and Scalable Reinforcement of Diffusion Models}},
  author = {Zhenglin Wan and Jiayu Chen and Zhengfeiyang Zhang and Pengfei Zhou and Wangbo Zhao and Fangyuan Kong and Pengfei Wan and Kun Gai and Yang You},
  journal = {arXiv preprint arXiv:2610.12572},
  year = {2026},
  eprint = {2610.12572},
  archivePrefix = {arXiv}
}

@article{xue2025awm,
  title = {{Advantage Weighted Matching: Aligning RL with Pretraining in Diffusion Models}},
  author = {Shuchen Xue and Chongjian Ge and Shilong Zhang and Yichen Li and Zhi-Ming Ma},
  journal = {arXiv preprint arXiv:2509.25050},
  year = {2025},
  eprint = {2509.25050},
  archivePrefix = {arXiv}
}

@article{potaptchik2025tilt,
  title = {{Tilt Matching for Scalable Sampling and Fine-Tuning}},
  author = {Peter Potaptchik and Cheuk-Kit Lee and Michael S. Albergo},
  journal = {arXiv preprint arXiv:2512.21829},
  year = {2025},
  eprint = {2512.21829},
  archivePrefix = {arXiv}
}

@article{zhu2026crd,
  title = {{Diffusion Reinforcement Learning via Centered Reward Distillation}},
  author = {Yuanzhi Zhu and Xi Wang and Stéphane Lathuilière and Vicky Kalogeiton},
  journal = {arXiv preprint arXiv:2603.14128},
  year = {2026},
  eprint = {2603.14128},
  archivePrefix = {arXiv}
}

@article{passaro2026dfr,
  title = {{Distribution-Based Regularization for Reward Fine-Tuning Diffusion and Flow Models}},
  author = {Romeo Passaro and Jeongjae Lee and Jong Chul Ye and Michael M. Bronstein and Yoshua Bengio and Alexander Tong and Danyal Rehman},
  journal = {arXiv preprint arXiv:2610.24897},
  year = {2026},
  eprint = {2610.24897},
  archivePrefix = {arXiv}
}

@article{lipman2022flow,
  title = {{Flow Matching for Generative Modeling}},
  author = {Yaron Lipman and Ricky T. Q. Chen and Heli Ben-Hamu and Maximilian Nickel and Matt Le},
  journal = {arXiv preprint arXiv:2210.02747},
  year = {2022},
  eprint = {2210.02747},
  archivePrefix = {arXiv}
}

@article{liu2022rectified,
  title = {{Flow Straight and Fast: Learning to Generate and Transfer Data with Rectified Flow}},
  author = {Xingchao Liu and Chengyue Gong and Qiang Liu},
  journal = {arXiv preprint arXiv:2209.03003},
  year = {2022},
  eprint = {2209.03003},
  archivePrefix = {arXiv}
}

@article{black2023ddpo,
  title = {{Training Diffusion Models with Reinforcement Learning}},
  author = {Kevin Black and Michael Janner and Yilun Du and Ilya Kostrikov and Sergey Levine},
  journal = {arXiv preprint arXiv:2305.13301},
  year = {2023},
  eprint = {2305.13301},
  archivePrefix = {arXiv}
}

@article{wu2023hpsv2,
  title = {{Human Preference Score v2: A Solid Benchmark for Evaluating Human Preferences of Text-to-Image Synthesis}},
  author = {Xiaoshi Wu and Yiming Hao and Keqiang Sun and Yixiong Chen and Feng Zhu and Rui Zhao and Hongsheng Li},
  journal = {arXiv preprint arXiv:2306.09341},
  year = {2023},
  eprint = {2306.09341},
  archivePrefix = {arXiv}
}

@article{fan2023dpok,
  title = {{DPOK: Reinforcement Learning for Fine-tuning Text-to-Image Diffusion Models}},
  author = {Ying Fan and Olivia Watkins and Yuqing Du and Hao Liu and Moonkyung Ryu and Craig Boutilier and Pieter Abbeel and Mohammad Ghavamzadeh and Kangwook Lee and Kimin Lee},
  journal = {arXiv preprint arXiv:2305.16381},
  year = {2023},
  eprint = {2305.16381},
  archivePrefix = {arXiv}
}

@article{kirstain2023pickapic,
  title = {{Pick-a-Pic: An Open Dataset of User Preferences for Text-to-Image Generation}},
  author = {Yuval Kirstain and Adam Polyak and Uriel Singer and Shahbuland Matiana and Joe Penna and Omer Levy},
  journal = {arXiv preprint arXiv:2305.01569},
  year = {2023},
  eprint = {2305.01569},
  archivePrefix = {arXiv}
}

@article{dhariwal2021guidance,
  title = {{Diffusion Models Beat GANs on Image Synthesis}},
  author = {Prafulla Dhariwal and Alex Nichol},
  journal = {arXiv preprint arXiv:2105.05233},
  year = {2021},
  eprint = {2105.05233},
  archivePrefix = {arXiv}
}

@article{liu2025flowgrpo,
  title = {{Flow-GRPO: Training Flow Matching Models via Online RL}},
  author = {Jie Liu and Gongye Liu and Jiajun Liang and Yangguang Li and Jiaheng Liu and Xintao Wang and Pengfei Wan and Di Zhang and Wanli Ouyang},
  journal = {arXiv preprint arXiv:2505.05470},
  year = {2025},
  eprint = {2505.05470},
  archivePrefix = {arXiv}
}

@article{xue2025dancegrpo,
  title = {{DanceGRPO: Unleashing GRPO on Visual Generation}},
  author = {Zeyue Xue and Jie Wu and Yu Gao and Fangyuan Kong and Lingting Zhu and Mengzhao Chen and Zhiheng Liu and Wei Liu and Qiushan Guo and Weilin Huang and Ping Luo},
  journal = {arXiv preprint arXiv:2505.07818},
  year = {2025},
  eprint = {2505.07818},
  archivePrefix = {arXiv}
}

@article{esser2024sd3,
  title = {{Scaling Rectified Flow Transformers for High-Resolution Image Synthesis}},
  author = {Patrick Esser and Sumith Kulal and Andreas Blattmann and Rahim Entezari and Jonas Müller and Harry Saini and Yam Levi and Dominik Lorenz and Axel Sauer and Frederic Boesel and Dustin Podell and Tim Dockhorn and Zion English and Kyle Lacey and Alex Goodwin and Yannik Marek and Robin Rombach},
  journal = {arXiv preprint arXiv:2403.03206},
  year = {2024},
  eprint = {2403.03206},
  archivePrefix = {arXiv}
}

@article{tan2026perceptual,
  title = {{When Policy Entropy Constraint Fails: Preserving Diversity in Flow-based RLHF via Perceptual Entropy}},
  author = {Xiaofeng Tan and Jun Liu and Bin-Bin Gao and Yuanting Fan and Xi Jiang and Chengjie Wang and Hongsong Wang and Feng Zheng},
  journal = {arXiv preprint arXiv:2605.12112},
  year = {2026},
  eprint = {2605.12112},
  archivePrefix = {arXiv}
}

@article{li2026tmpo,
  title = {{TMPO: Trajectory Matching Policy Optimization for Diverse and Efficient Diffusion Alignment}},
  author = {Jiaming Li and Chenyu Zhu and Nanxi Yi and Youjun Bao and Li Sun and Quanying Lv and Xiang Fang and Daizong Liu and Jianjun Li and Kun He and Bowen Zhou and Zhiyuan Ma},
  journal = {arXiv preprint arXiv:2605.10983},
  year = {2026},
  eprint = {2605.10983},
  archivePrefix = {arXiv}
}

@inproceedings{fan2025orw,
  title = {{Online Reward-Weighted Fine-Tuning of Flow Matching with Wasserstein Regularization}},
  author = {Jiajun Fan and Shuaike Shen and Chaoran Cheng and Yuxin Chen and Chumeng Liang and Ge Liu},
  booktitle = {International Conference on Learning Representations (ICLR)},
  year = {2025}
}

@article{kynkaanniemi2024interval,
  title = {{Applying Guidance in a Limited Interval Improves Sample and Distribution Quality in Diffusion Models}},
  author = {Tuomas Kynkäänniemi and Miika Aittala and Tero Karras and Samuli Laine and Timo Aila and Jaakko Lehtinen},
  journal = {arXiv preprint arXiv:2404.07724},
  year = {2024},
  eprint = {2404.07724},
  archivePrefix = {arXiv}
}

@article{barcelo2024hrf,
  title = {{Avoiding mode collapse in diffusion models fine-tuned with reinforcement learning}},
  author = {Roberto Barceló and Cristóbal Alcázar and Felipe Tobar},
  journal = {arXiv preprint arXiv:2410.08315},
  year = {2024},
  eprint = {2410.08315},
  archivePrefix = {arXiv}
}

@article{jena2024aig,
  title = {{Elucidating Optimal Reward-Diversity Tradeoffs in Text-to-Image Diffusion Models}},
  author = {Rohit Jena and Ali Taghibakhshi and Sahil Jain and Gerald Shen and Nima Tajbakhsh and Arash Vahdat},
  journal = {arXiv preprint arXiv:2409.06493},
  year = {2024},
  eprint = {2409.06493},
  archivePrefix = {arXiv}
}

@article{hamidieh2026poem,
  title = {{PoEM: Predicting RL Outcomes from Existing Policies}},
  author = {Kimia Hamidieh and Giannis Daras and Antonio Torralba},
  journal = {arXiv preprint arXiv:2609.30226},
  year = {2026},
  eprint = {2609.30226},
  archivePrefix = {arXiv}
}

@inproceedings{radford2021clip,
  title     = {Learning Transferable Visual Models From Natural Language Supervision},
  author    = {Radford, Alec and Kim, Jong Wook and Hallacy, Chris and Ramesh, Aditya and Goh, Gabriel and Agarwal, Sandhini and Sastry, Girish and Askell, Amanda and Mishkin, Pamela and Clark, Jack and Krueger, Gretchen and Sutskever, Ilya},
  booktitle = {International Conference on Machine Learning (ICML)},
  year      = {2021}
}

@inproceedings{caron2021dino,
  title     = {Emerging Properties in Self-Supervised Vision Transformers},
  author    = {Caron, Mathilde and Touvron, Hugo and Misra, Ishan and J{\'e}gou, Herv{\'e} and Mairal, Julien and Bojanowski, Piotr and Joulin, Armand},
  booktitle = {IEEE/CVF International Conference on Computer Vision (ICCV)},
  year      = {2021}
}

@article{friedman2023vendi,
  title   = {The Vendi Score: A Diversity Evaluation Metric for Machine Learning},
  author  = {Friedman, Dan and Dieng, Adji Bousso},
  journal = {Transactions on Machine Learning Research},
  year    = {2023}
}

@inproceedings{hessel2021clipscore,
  title     = {{CLIPScore}: A Reference-free Evaluation Metric for Image Captioning},
  author    = {Hessel, Jack and Holtzman, Ari and Forbes, Maxwell and Le Bras, Ronan and Choi, Yejin},
  booktitle = {Conference on Empirical Methods in Natural Language Processing (EMNLP)},
  year      = {2021}
}

@inproceedings{hu2022lora,
  title     = {{LoRA}: Low-Rank Adaptation of Large Language Models},
  author    = {Hu, Edward J. and Shen, Yelong and Wallis, Phillip and Allen-Zhu, Zeyuan and Li, Yuanzhi and Wang, Shean and Wang, Lu and Chen, Weizhu},
  booktitle = {International Conference on Learning Representations (ICLR)},
  year      = {2022}
}

@article{balaji2022ediffi,
  title   = {{eDiff-I}: Text-to-Image Diffusion Models with an Ensemble of Expert Denoisers},
  author  = {Balaji, Yogesh and Nah, Seungjun and Huang, Xun and Vahdat, Arash and Song, Jiaming and Zhang, Qinsheng and Kreis, Karsten and Aittala, Miika and Aila, Timo and Laine, Samuli and Catanzaro, Bryan and Karras, Tero and Liu, Ming-Yu},
  journal = {arXiv preprint arXiv:2211.01324},
  year    = {2022}
}

@inproceedings{podell2024sdxl,
  title     = {{SDXL}: Improving Latent Diffusion Models for High-Resolution Image Synthesis},
  author    = {Podell, Dustin and English, Zion and Lacey, Kyle and Blattmann, Andreas and Dockhorn, Tim and M{\"u}ller, Jonas and Penna, Joe and Rombach, Robin},
  booktitle = {International Conference on Learning Representations (ICLR)},
  year      = {2024}
}

@inproceedings{meng2022sdedit,
  title     = {{SDEdit}: Guided Image Synthesis and Editing with Stochastic Differential Equations},
  author    = {Meng, Chenlin and He, Yutong and Song, Yang and Song, Jiaming and Wu, Jiajun and Zhu, Jun-Yan and Ermon, Stefano},
  booktitle = {International Conference on Learning Representations (ICLR)},
  year      = {2022}
}

@inproceedings{choi2022p2,
  title     = {Perception Prioritized Training of Diffusion Models},
  author    = {Choi, Jooyoung and Lee, Jungbeom and Shin, Chaehun and Kim, Sungwon and Kim, Hyunwoo and Yoon, Sungroh},
  booktitle = {IEEE/CVF Conference on Computer Vision and Pattern Recognition (CVPR)},
  year      = {2022}
}

@article{li2025mixgrpo,
  title   = {{MixGRPO}: Unlocking Flow-based {GRPO} Efficiency with Mixed {ODE-SDE}},
  author  = {Li, Junzhe and Cui, Yutao and Huang, Tao and Ma, Yinping and Fan, Chun and Yang, Miles and Zhong, Zhao and Bo, Liefeng},
  journal = {arXiv preprint arXiv:2507.21802},
  year    = {2025}
}

@article{he2025tempflow,
  title   = {{TempFlow-GRPO}: When Timing Matters for {GRPO} in Flow Models},
  author  = {He, Xiaoxuan and Fu, Siming and Zhao, Yuke and Li, Wanli and Yang, Jian and Yin, Dacheng and Rao, Fengyun and Zhang, Bo},
  journal = {arXiv preprint arXiv:2508.04324},
  year    = {2025}
}

@inproceedings{kirk2024rlhf,
  title     = {Understanding the Effects of {RLHF} on {LLM} Generalisation and Diversity},
  author    = {Kirk, Robert and Mediratta, Ishita and Nalmpantis, Christoforos and Luketina, Jelena and Hambro, Eric and Grefenstette, Edward and Raileanu, Roberta},
  booktitle = {International Conference on Learning Representations (ICLR)},
  year      = {2024}
}

@inproceedings{liu2026diversegrpo,
  title     = {{DiverseGRPO}: Mitigating Mode Collapse in Image Generation via Diversity-Aware {GRPO}},
  author    = {Liu, Henglin and Huang, Huijuan and Wang, Jing and Liu, Chang and Li, Xiu and Ji, Xiangyang},
  booktitle = {IEEE/CVF Conference on Computer Vision and Pattern Recognition (CVPR)},
  year      = {2026}
}

@inproceedings{chen2026d2align,
  title     = {Taming Preference Mode Collapse via Directional Decoupling Alignment in Diffusion Reinforcement Learning},
  author    = {Chen, Chubin and Hu, Sujie and Zhu, Jiashu and Wu, Meiqi and Chen, Jintao and Li, Yanxun and Huang, Nisha and Fang, Chengyu and Wu, Jiahong and Chu, Xiangxiang and Li, Xiu},
  booktitle = {IEEE/CVF Conference on Computer Vision and Pattern Recognition (CVPR)},
  year      = {2026}
}

@inproceedings{kazimi2026dppgrpo,
  title     = {Diverse Video Generation with Determinantal Point Process-Guided Policy Optimization},
  author    = {Kazimi, Tahira and Dunlop, Connor and Yanardag, Pinar},
  booktitle = {IEEE/CVF Conference on Computer Vision and Pattern Recognition (CVPR)},
  year      = {2026}
}

@inproceedings{harrington2026nevertoolate,
  title     = {It's Never Too Late: Noise Optimization for Collapse Recovery in Trained Diffusion Models},
  author    = {Harrington, Anne and Koepke, A. Sophia and Karthik, Shyamgopal and Darrell, Trevor and Efros, Alexei A.},
  booktitle = {IEEE/CVF Conference on Computer Vision and Pattern Recognition (CVPR)},
  year      = {2026}
}

@inproceedings{yan2026doless,
  title     = {Do Less, Achieve More: Do We Need Every-Step Optimization for {RL} Fine-tuning of Diffusion Models?},
  author    = {Yan, Renye and Cheng, Jikang and Sun, Shikun and Sun, Yi and Wu, You and Peng, Wei and Wang, Zongwei and Liang, Ling and Xing, Junliang and Cai, Yimao},
  booktitle = {IEEE/CVF Conference on Computer Vision and Pattern Recognition (CVPR)},
  year      = {2026}
}

@inproceedings{wang2026grpoguard,
  title     = {{GRPO-Guard}: Mitigating Implicit Over-Optimization in Flow Matching via Regulated Clipping},
  author    = {Wang, Jing and Liang, Jiajun and Liu, Jie and Liu, Henglin and Liu, Gongye and Zheng, Jun and Pang, Wanyuan and Ma, Ao and Xie, Zhenyu and Wang, Xintao and Wang, Meng and Wan, Pengfei and Liang, Xiaodan},
  booktitle = {IEEE/CVF Conference on Computer Vision and Pattern Recognition (CVPR)},
  year      = {2026}
}

@inproceedings{ge2026expandprune,
  title     = {Expand and Prune: Maximizing Trajectory Diversity for Effective {GRPO} in Generative Models},
  author    = {Ge, Shiran and Huang, Chenyi and Ai, Yuang and Fan, Qihang and Huang, Huaibo and He, Ran},
  booktitle = {IEEE/CVF Conference on Computer Vision and Pattern Recognition (CVPR)},
  year      = {2026}
}

@inproceedings{chen2026mapreduce,
  title     = {{MapReduce LoRA}: Advancing the {Pareto} Front in Multi-Preference Optimization for Generative Models},
  author    = {Chen, Chieh-Yun and Wang, Zhonghao and Chen, Qi and Ye, Zhifan and Shi, Min and Zhao, Yue and Zhao, Yinan and Qu, Hui and Lin, Wei-An and Shen, Yiru and Kale, Ajinkya and Essa, Irfan and Shi, Humphrey},
  booktitle = {IEEE/CVF Conference on Computer Vision and Pattern Recognition (CVPR)},
  year      = {2026}
}
}
\clearpage
\appendix
\paragraph{Overview.} The main paper shows that RL tuning collapses diversity in the first, high-noise sampling steps, where the reward is largely redundant but training receives its signal, and that late activation removes the adapter from these steps only at sampling. This supplement backs each part of that argument: the proofs and numerical checks behind the entropy budget and the reward share (Secs.~\ref{sec:proofs} and~\ref{sec:checks}); the bound that ties the reward signal to high noise, and how ART's prompt-level target departs from the statewise tilt (Sec.~\ref{sec:statewise}); the latent-entropy measurement of the main paper's Sec.~5 (Sec.~\ref{sec:hutchinson}); further results on SD3.5-M, including guidance, the released Flow-GRPO adapter, per-prompt diversity, AIG, sampling cost and training variants (Sec.~\ref{sec:more}); three extensions that did not pass rules fixed in advance (Sec.~\ref{sec:negative}); all saved images, without selection (Sec.~\ref{sec:qual}); and implementation details (Sec.~\ref{sec:impl}).

\section{Proofs}
\label{sec:proofs}
\paragraph{Notation.} The forward path is $x_t = (1-t)x_0 + t\varepsilon$, so $x_t \mid x_0 \sim \mathcal{N}((1-t)x_0, t^2 I)$. Sampling integrates $dx/dt = v(x,t)$ from $t = 1$ to $0$, and the marginals satisfy the continuity equation $\partial_t p_t + \nabla\!\cdot(p_t v) = 0$.

\paragraph{Entropy budget (main paper, Prop.~1).} For $H(p_t) = -\int p_t \log p_t$,
$\tfrac{d}{dt}H(p_t) = -\int \partial_t p_t (\log p_t + 1) = \int \nabla\!\cdot(p_t v)\log p_t = -\int p_t\, v\cdot\nabla\log p_t = \E_{p_t}[\nabla\!\cdot v]$,
using integration by parts and $\int \nabla\!\cdot(p_t v) = 0$. Integrating over $[0,1]$ gives $H(p_0) = H(p_1) - \int_0^1 \E_{p_t}[\nabla\!\cdot v]\,dt$. Writing the same for $v' = v - D$ with the same $p_1$ and subtracting gives the budget. For the exact tilt, $D = \eta g^\star + O(\eta^2)$ and $p'_t = p_t + O(\eta)$, so the direct term is $\eta\int \E_{p_t}[\nabla\!\cdot g^\star]\,dt + O(\eta^2)$. Tweedie's formula for this path gives $\nabla_{x_t}\E[R \mid x_t] = \tfrac{1-t}{t^2}\Cov(R, x_0 \mid x_t)$, so $g^\star = \tfrac{1}{t}\Cov(R, x_0 \mid x_t) = \tfrac{t}{1-t}\nabla V_t$ and $\nabla\!\cdot g^\star = \tfrac{t}{1-t}\Delta V_t$. Finally $\E_p[\Delta V] = -\E_p[\nabla\log p \cdot \nabla V]$ by integration by parts.

\paragraph{Direct reward by noise level.} The first-order change in expected reward splits in the same way as the entropy. Along $v' = v - D$, $\tfrac{d}{dt}\E_{p'_t}[V_t] = \E_{p'_t}[\partial_t V_t + (v - D)\cdot\nabla V_t]$, and $\E_{p_t}[\partial_t V_t + v\cdot\nabla V_t] = \tfrac{d}{dt}\E_{p_t}[V_t] = 0$. With $V_1 \equiv \E[R]$ and $V_0 = R$, the reward change is $\int_0^1 \E_{p'_t}[D\cdot\nabla V_t]\,dt$ (direct) plus a transport term. For $D = \eta g^\star$ the direct rate is $\eta\tfrac{t}{1-t}\E_{p_t}\|\nabla V_t\|^2$. The forward process solves $dx = -\tfrac{x}{1-t}dt + g\,dW$ with $g^2 = 2t/(1-t)$, and $V_t(x_t) = \E[R \mid x_t]$ is a martingale in reverse time, so its quadratic variation gives $-\tfrac{d}{dt}\Var(V_t(x_t)) = g^2\,\E\|\nabla V_t\|^2$. The direct rate is therefore $-\tfrac{\eta}{2}\tfrac{d}{dt}\Var(V_t)$, and integrating from $\tau$ to $1$, where $\Var(V_1) = 0$, gives $\tfrac{\eta}{2}\Var(V_\tau)$. The total direct gain is $\tfrac{\eta}{2}\Var(R)$, half of the first-order total $\eta\Var(R)$; the transport term supplies the other half.

\paragraph{Gaussian price.} For $p_0 = \mathcal{N}(0,1)$ and $R = -x^2/2$, write $a_t^2 = (1-t)^2 + t^2$. The posterior is $x_0 \mid x_t \sim \mathcal{N}(m_t x_t, s_t^2)$ with $m_t = (1-t)/a_t^2$, so $V_t = -\tfrac12(m_t^2 x_t^2 + s_t^2)$, $\Delta V_t = -m_t^2$ and $\E\|\nabla V_t\|^2 = m_t^4 a_t^2$. The price is $\rho(t) = 1/(m_t^2 a_t^2) = a_t^2/(1-t)^2$. Since $\nabla\!\cdot v$ is constant in $x$ for a Gaussian, the transport term of the entropy vanishes, and the direct term is $-\eta\int_0^1 t(1-t)/a_t^4\,dt = -\eta/2$ (substitute $w = 2t - 1$ and use $\tfrac{d}{dw}\tfrac{w}{1+w^2} = \tfrac{1-w^2}{(1+w^2)^2}$), which matches $\tfrac{d}{d\eta}\big[-\tfrac12\log(1+\eta)\big]_{\eta=0}$.

\paragraph{NFT minimizer (main paper, Eq.~1).} With $\Delta = v_\theta - v_{\text{old}}$ and $\delta = u - v_{\text{old}}$, the NFT objective at $x_t$ is $\E[r\|\delta - \beta\Delta\|^2 + (1-r)\|\delta + \beta\Delta\|^2 \mid x_t]$, ignoring the per-branch normalization. Its gradient in $\Delta$ vanishes at $\beta\Delta = \E[a\,\delta \mid x_t]$ with $a = 2r - 1$. Since $u = (x_t - x_0)/t$ and $v_{\text{old}} = (x_t - \xhat^{\text{old}})/t$, $\delta = (\xhat^{\text{old}} - x_0)/t$, and $\E[a(x_0 - \xhat^{\text{old}}) \mid x_t] = \Cov(a, x_0 \mid x_t) + \E[a \mid x_t]\,e(x_t)$. This holds for any distribution of endpoints, including one that mixes older policies.

\section{Numerical checks}
\label{sec:checks}
We take $p_0$ on a 1-d grid, compute $V_t$ and $v$ by quadrature on a second grid for 400 to 800 values of $t$, and compare with closed forms (scripts \texttt{check\_entropy.py} and \texttt{check\_reward\_share.py}).

\begin{table}[h]
  \centering\scriptsize\setlength{\tabcolsep}{3pt}
  \caption{First-order entropy change per unit $\eta$ on $p_0 = \tfrac12\mathcal{N}(-1.5, 0.5^2) + \tfrac12\mathcal{N}(1.5, 0.5^2)$: the two terms of the budget against the exact derivative $-\Cov(R, \log p_0)$.}
  \label{tab:check-entropy}
  \begin{tabular}{lrrrr}
    \toprule
    Reward & Direct & Transport & Sum & Exact \\
    \midrule
    $\tanh(x)$ & $0.0000$ & $0.0000$ & $0.0000$ & $0.0000$ \\
    $\tanh(x - 1.5)$ & $+0.0550$ & $-0.0515$ & $+0.0035$ & $+0.0035$ \\
    $-x^2/2$ & $-0.3056$ & $+0.1760$ & $-0.1297$ & $-0.1297$ \\
    $x$ & $0.0000$ & $0.0000$ & $0.0000$ & $0.0000$ \\
    \bottomrule
  \end{tabular}
\end{table}

\begin{table*}[t]
  \centering\scriptsize\setlength{\tabcolsep}{2.6pt}
  \caption{Direct reward gain of the exact tilt per unit $\eta$: total, and the share above $\tau$, which equals $\Var(V_\tau)/2$ on every row; and the price $\rho(\tau)$.}
  \label{tab:check-share}
  \begin{tabular}{lcccc}
    \toprule
    Prior and reward & $\Var(R)/2$ & Direct & Share above $0.5$ / $0.85$ & $\rho(0.5)$ / $\rho(0.85)$ / $\rho(0.96)$ \\
    \midrule
    Gaussian, $-x^2/2$ & $0.250$ & $0.250$ & $0.250$ / $0.001$ & $2.0$ / $33$ / $577$ \\
    Mixture, $-x^2/2$ & $0.297$ & $0.297$ & $0.177$ / $0.001$ & $1.1$ / $29$ / $487$ \\
    Mixture, $\tanh(x - 1.5)$ & $0.166$ & $0.166$ & $0.680$ / $0.063$ & $-0.35$ / $-0.42$ / $-0.42$ \\
    \bottomrule
  \end{tabular}
\end{table*}
The price is large and growing with $t$ for rewards that are concave around the modes, and negative when the reward favors a low-density region between them. The trained adapters in the paper are not first-order tilts: Table~1 of the paper shows the adapter above $t = 0.85$ reaching $+2.62$, far more than the first-order direct share above that level would allow. Nor does the measured direct term of the trained NFT adapter concentrate at high noise (Sec.~\ref{sec:hutchinson}): the first-order price is a property of the exact tilt, not of what online RL learns.

\section{Statewise analysis of ART}
\label{sec:statewise}
This section gives the bound behind the main paper's Sec.~6.4, which ties the reward signal to high noise, and shows that ART's prompt-level target, unlike the statewise tilt, does not shrink at low noise, consistent with ART obtaining less of its gain at high noise than NFT (main paper, Sec.~6.3). ART applies one prompt-level displacement $G(c) \propto \Cov(R, x_0 \mid c)$ at every visited state, while the first-order target is statewise.

\begin{lemma}[Total covariance]
For every $t$, $\Cov(R, x_0 \mid c) = \E[\Cov(R, x_0 \mid x_t)] + \Cov(\E[R \mid x_t], \xhat(x_t))$, with outer moments over $x_t \sim p_t(\cdot \mid c)$. At $t = 1$, $x_1 = \varepsilon$ is independent of $x_0$, the second term vanishes, and $G$ is the exact statewise tilt.
\end{lemma}

\begin{proposition}[The statewise tilt vanishes at low noise]
If $R$ is $L$-Lipschitz, $\E\|g^\star(x_t)\| \le L\,\E\tr\Sigma_{0|t}/t \le L \min(\tr\Cov(x_0 \mid c)/t,\; d\,t/(1-t)^2)$.
\end{proposition}
\emph{Proof.} For unit $u$, $\Cov(R, u^\top x_0 \mid x_t) \le \Var(R \mid x_t)^{1/2}(u^\top\Sigma_{0|t}u)^{1/2}$, and $\Var(R \mid x_t) \le \E[(R(x_0) - R(\xhat))^2 \mid x_t] \le L^2\tr\Sigma_{0|t}$. The bounds on the posterior error come from the estimators $\E[x_0 \mid c]$ and $x_t/(1-t)$. \qed

\paragraph{Probe on SD3.5-M.} For 32 PickScore prompts we roll out $K = 12$ trajectories and at every state of two trajectories per prompt draw 32 DDPM-ancestral branches to $t = 0$, whose reward--endpoint covariance is an unbiased but noisy estimate of $\Cov(R, x_0 \mid x_t)$ in $65{,}536$ latent dimensions. Scoring estimators only with unbiased quantities (inner products with one branch half, cross products of the two halves), $G$ has a reliability-corrected cosine of $0.36$ with the true covariance at $t = 1$ and exceeds the statewise tilt in norm by $5.5\times$ at $t = 1$, $41\times$ at $t = 0.79$ and $395\times$ at $t = 0.28$. Below $t \approx 0.9$, no multiple of $G$ predicts the tilt better than zero (relative MSE $\ge 0.98$ at the best scale).

\begin{figure}[t]
  \centering
  \includegraphics[width=\linewidth]{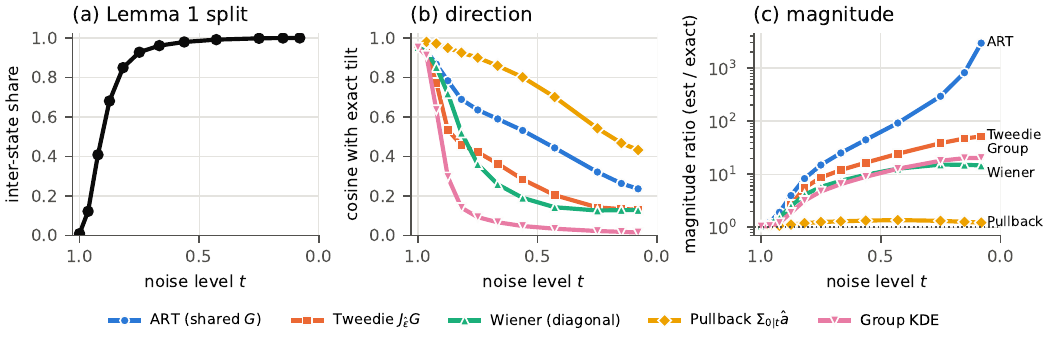}
  \caption{Exact statewise tilt versus estimators on analytic Gaussian mixtures ($d = 64$, sigmoid reward, 32 prompts, $K = 24$). Pure noise is on the left.}
  \label{fig:exp0a}
\end{figure}

\begin{figure}[t]
  \centering
  \includegraphics[width=\linewidth]{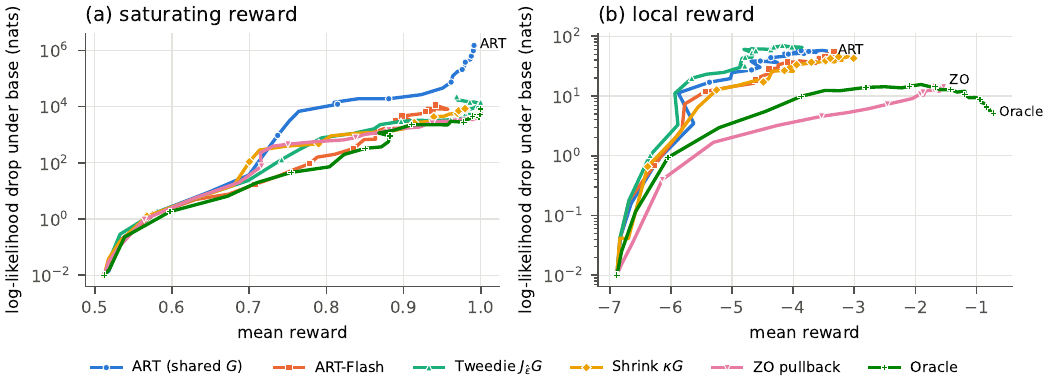}
  \caption{Reward--drift frontiers in toy RL on analytic mixtures (medians over three seeds; lower right is better).}
  \label{fig:toy}
\end{figure}

\paragraph{Analytic mixtures and toy RL.} On 4-mode Gaussian mixtures in $d = 64$ with exact posteriors, the inter-state share of the prompt covariance grows from $1\%$ at $t = 1$ to $93\%$ at $t = 0.75$, and $G$ overshoots the statewise tilt by $4\times$, $15\times$ and about $300\times$ at $t = 0.875$, $0.75$ and $0.25$ (Fig.~\ref{fig:exp0a}). In toy RL ($d = 16$, MLP residual, three seeds), the oracle statewise tilt reaches reward $0.88$ at a base log-likelihood of $-431$, against $-26{,}623$ for ART (Fig.~\ref{fig:toy}). Estimators of the statewise magnitude built on these results (Jacobian shrinkage, a calibrated schedule, a Wiener filter) reach higher reward than ART on SD3.5-M at its published learning rate but not at its tuned one ($+2.93$, $+2.74$ and $+2.91$ against $+3.02$; Table~\ref{tab:small}); we therefore do not use them.


\section{Entropy measurement on SD3}
\label{sec:hutchinson}
\paragraph{Estimator.} For each of 32 held-out prompts (a fixed random subset) and 4 seeds, we integrate the 40-step ODE from the evaluation noise and, at every step, estimate $\nabla\!\cdot v$ for the base and the tuned velocity with $\hat d = \tfrac{1}{2\epsilon}\, z^\top\big(v(x + \epsilon z) - v(x - \epsilon z)\big)$ averaged over two Rademacher probes $z$, with $\epsilon = 0.05$ in latent units (finite differences, since forward-mode autodiff does not cover the attention kernels). The latent has $16 \times 64 \times 64 = 65{,}536$ dimensions. The same probe sequence is used for both fields, so the direct term $\E[\nabla\!\cdot D]$ is a paired difference. The transport term needs $\E_{p_t}[\nabla\!\cdot v_{\text{base}}]$ on the base path, which we estimate once from the same noise and reuse for every adapter. Integrals use the sampler's own step sizes. One run takes about 15 minutes on one H100 after loading the model.

\paragraph{Checks.} At $t = 1$, where the exact field is $v(x, 1) = x - \E[x_0]$ with divergence $65{,}536$, the estimate is $67{,}219$. On the base path, the direct term of NFT seed 42 is $-2{,}931$ nats against $-3{,}075$ on its own path, so the conclusion does not depend on which path the displacement is evaluated on. Standard errors of the direct integrals are $38$--$126$ nats for NFT and $65$--$262$ for ART, depending on whether steps are treated as independent or fully correlated.

\begin{table}[h]
  \centering\scriptsize\setlength{\tabcolsep}{2.4pt}
  \caption{Entropy budget (nats) of paper-scale NFT and ART, seed 42 after 500 rollouts, on 16 of the 32 prompts under other estimator settings; each row changes one setting from the first. ``Below $0.5$'' is the share of NFT's total change at $t \le 0.5$.}
  \label{tab:div-check}
  \resizebox{\linewidth}{!}{\begin{tabular}{lrrrrr}
\toprule
Setting & NFT direct & NFT total & below $0.5$ & ART direct & ART total \\
\midrule
$\epsilon = 0.05$, 2 probes, 40 steps & $-3207$ & $-8219$ & $92.0\%$ & $+5803$ & $+19799$ \\
$\epsilon = 0.025$ & $-2894$ & $-7763$ & $92.0\%$ & $+5747$ & $+21892$ \\
$\epsilon = 0.1$ & $-4268$ & $-9333$ & $91.6\%$ & -- & -- \\
8 probes & $-3226$ & $-8236$ & $92.0\%$ & -- & -- \\
80 steps & $-3660$ & $-7677$ & $92.2\%$ & $+5727$ & $+21447$ \\
\bottomrule
\end{tabular}
}
\end{table}

\paragraph{Stability.} Table~\ref{tab:div-check} recomputes the budget with the finite-difference step halved and doubled, eight probes, and an 80-step grid. Where the change occurs is stable: the share of NFT's total below $t = 0.5$ stays between $91.6$ and $92.2\%$, and that of its direct term between $82$ and $86\%$. The magnitudes move more. Halving $\epsilon$ shrinks NFT's direct term by $10\%$ and its total by $6\%$, and doubling it enlarges them by $33\%$ and $14\%$, as expected from the $O(\epsilon^2)$ bias of central differences; extrapolating to $\epsilon \to 0$ gives a direct term about $13\%$ smaller in magnitude than at $\epsilon = 0.05$. Eight probes change the direct term by $0.6\%$. On 80 steps the direct term grows by $14\%$ and the transport term shrinks by $20\%$, and the total changes by $7\%$. ART's direct term changes by at most $1.3\%$, and its total stays positive ($+19.8$k to $+21.9$k). The totals differ from the 32-prompt values of the main paper because the prompts differ. None of these changes affects the conclusions of the main paper's Sec.~5.

\begin{table}[h]
  \centering\scriptsize\setlength{\tabcolsep}{2.4pt}
  \caption{Change in latent entropy (nats) by noise band, from the entropy budget (main paper, Prop.~1): direct term on the tuned path, transport term against the base path, and their sum. Paper-scale adapters after 500 rollouts.}
  \label{tab:div-bands}
  \resizebox{\linewidth}{!}{\begin{tabular}{llrrrrr}
\toprule
Run & Term & $t > 0.96$ & $0.85$--$0.96$ & $0.5$--$0.85$ & $t \le 0.5$ & Total \\
\midrule
NFT, seed 42 & Direct & $+16$ & $-18$ & $-495$ & $-2577$ & $-3075$ \\
 & Transport & $-1$ & $+1$ & $+47$ & $-2934$ & $-2887$ \\
 & Total & $+15$ & $-17$ & $-449$ & $-5511$ & $-5962$ \\
\midrule
NFT, seed 43 & Direct & $+21$ & $+10$ & $-302$ & $-2270$ & $-2541$ \\
 & Transport & $-1$ & $+2$ & $+66$ & $-3128$ & $-3061$ \\
 & Total & $+20$ & $+12$ & $-236$ & $-5398$ & $-5602$ \\
\midrule
ART, seed 42 & Direct & $+77$ & $+490$ & $+3333$ & $+2446$ & $+6346$ \\
 & Transport & $-2$ & $+16$ & $+814$ & $+15892$ & $+16720$ \\
 & Total & $+74$ & $+506$ & $+4147$ & $+18338$ & $+23066$ \\
\midrule
ART, seed 43 & Direct & $+38$ & $+424$ & $+3697$ & $+4634$ & $+8793$ \\
 & Transport & $-4$ & $+15$ & $+854$ & $+16782$ & $+17647$ \\
 & Total & $+35$ & $+439$ & $+4550$ & $+21416$ & $+26439$ \\
\bottomrule
\end{tabular}
}
\end{table}
Table~\ref{tab:div-bands} gives the split used in the main text. NFT's change above $t = 0.85$ is $-2$ and $+32$ nats, against totals of $-5{,}962$ and $-5{,}602$. ART's direct and transport terms are both positive.

\section{Additional results on SD3.5-M}
\label{sec:more}
All held-out numbers use 256 test prompts, 4 seeds per prompt and a 40-step ODE from shared noise. Tables never mix clusters. Subscripts are standard errors across training seeds.

\paragraph{$\beta = 0.5$ at paper scale.} At rollout 300 (two seeds each, H100 cluster), NFT with $\beta = 0.5$ reaches $+3.74$ against $+3.59$ for NFT with $\beta = 1$. Against NFT at rollout 300, $\tau = 0.98$ reaches $+3.70$ with CLIP diversity $+3\%$, latent diversity $+6\%$ and drift $-6\%$, and $\tau = 0.96$ reaches $+3.64$ with $+13\%$, $+14\%$ and $-14\%$. The main paper compares $\tau = 0.98$ with NFT after 500 rollouts. AIG-u retuned on these checkpoints to the same rewards ($p = 0.1$ and $0.25$: $+3.71$ and $+3.65$, against $+3.70$ and $+3.64$ for $\tau = 0.98$ and $0.96$) has lower CLIP, DINO and latent diversity on both seeds, the last by $0.04$--$0.06$.

\paragraph{All values of $\beta$ and $\tau$.} Table~\ref{tab:recipe-full} extends the main paper's Table~4 (B200 cluster) with $\tau = 0.93$ and $0.85$. Late activation raises CLIP diversity by nearly the same share at $\beta = 1$, $0.5$ and $0.25$: $+13$ to $+15\%$ at $\tau = 0.98$, $+27$ to $+28\%$ at $0.96$ and $+45$ to $+47\%$ at $0.93$. Its reward cost at $\beta = 0.25$ is similar to that at $\beta = 0.5$, but $\beta = 0.25$ starts from a lower reward and CLIP diversity, so it stays below $\beta = 0.5$ at every $\tau$.

\paragraph{HPSv2.1 as the reward.} Table~\ref{tab:hps-recipe} repeats the comparison of the main paper's Sec.~6.5 with NFT tuned on HPSv2.1. Late activation costs $\beta = 0.5$ less reward than $\beta = 1$ at $\tau = 0.96$ and $0.93$ ($0.0054$ \vs $0.0067$ and $0.0122$ \vs $0.0143$), the same direction as with PickScore, but two seeds per arm are not enough to conclude. Against default NFT ($0.3509$, CLIP diversity $0.111$, latent diversity $0.899$, drift $0.869$), $\beta = 0.5$ with $\tau = 0.98$ and $0.96$ has HPSv2.1 $0.3536$ and $0.3504$, CLIP diversity $0.114$ and $0.126$, latent diversity $0.951$ and $0.998$, and drift $0.792$ and $0.715$.

\begin{table}[t]
  \centering\scriptsize\setlength{\tabcolsep}{2.8pt}
  \caption{NFT at four values of $\beta$ with late activation at every $\tau$ we evaluated (small scale, 300 rollouts, B200 cluster). Late activation acts on the same checkpoints as the full-path row above it.}
  \label{tab:recipe-full}
  \resizebox{\linewidth}{!}{\begin{tabular}{llcrrrrrr}
\toprule
 & Sampling & $n$ & $\Delta$Pick & HPS & CLIP & Div. lat. & Div. CLIP & Drift \\
\midrule
$\beta = 1$ & Full path & 4 & 3.238 & 0.327 & 26.97 & 0.765 & 0.118 & 0.802 \\
 & $\tau = 0.98$ & 4 & 3.184 & 0.325 & 27.03 & 0.876 & 0.135 & 0.676 \\
 & $\tau = 0.96$ & 4 & 3.088 & 0.322 & 27.00 & 0.937 & 0.150 & 0.600 \\
 & $\tau = 0.93$ & 4 & 2.917 & 0.315 & 26.95 & 0.993 & 0.171 & 0.507 \\
 & $\tau = 0.85$ & 4 & 2.458 & 0.299 & 26.72 & 1.047 & 0.210 & 0.359 \\
$\beta = 0.5$ & Full path & 4 & 3.414 & 0.327 & 27.08 & 0.731 & 0.107 & 0.825 \\
 & $\tau = 0.98$ & 4 & 3.387 & 0.326 & 27.14 & 0.827 & 0.121 & 0.709 \\
 & $\tau = 0.96$ & 4 & 3.317 & 0.323 & 27.18 & 0.889 & 0.135 & 0.637 \\
 & $\tau = 0.93$ & 4 & 3.158 & 0.318 & 27.17 & 0.954 & 0.155 & 0.546 \\
 & $\tau = 0.85$ & 4 & 2.703 & 0.302 & 26.96 & 1.026 & 0.193 & 0.398 \\
$\beta = 0.25$ & Full path & 2 & 3.298 & 0.328 & 26.85 & 0.739 & 0.101 & 0.874 \\
 & $\tau = 0.98$ & 2 & 3.271 & 0.328 & 26.90 & 0.836 & 0.115 & 0.772 \\
 & $\tau = 0.96$ & 2 & 3.211 & 0.326 & 26.96 & 0.902 & 0.129 & 0.709 \\
 & $\tau = 0.93$ & 2 & 3.073 & 0.322 & 26.98 & 0.976 & 0.148 & 0.628 \\
$\beta = 2$ & Full path & 2 & 3.095 & 0.322 & 26.99 & 0.768 & 0.132 & 0.755 \\
\bottomrule
\end{tabular}
}
\end{table}

\begin{table*}[t]
  \centering\scriptsize\setlength{\tabcolsep}{3pt}
  \caption{Paper scale, two seeds, by rollout (H100 cluster). Renoised ART reaches a PickScore similar to NFT's from 200 to 400 rollouts with higher latent but lower CLIP diversity and more drift.}
  \label{tab:paper}
  \begin{tabular}{llccccccc}
\toprule
Rollouts & Method & $n$ & $\Delta$PickScore & HPSv2.1 & CLIPScore & Div.\ latent & Div.\ CLIP & Drift \\
\midrule
200 & DiffusionNFT (EMA) & 2 & $3.509_{\pm 0.026}$ & $0.330_{\pm 0.000}$ & $27.32_{\pm 0.01}$ & $0.751_{\pm 0.015}$ & $0.111_{\pm 0.002}$ & $0.799_{\pm 0.002}$ \\
 & Renoised ART & 2 & $3.523_{\pm 0.089}$ & $0.325_{\pm 0.000}$ & $27.21_{\pm 0.36}$ & $0.857_{\pm 0.024}$ & $0.094_{\pm 0.002}$ & $0.975_{\pm 0.002}$ \\
 & ART & 2 & $3.422_{\pm 0.026}$ & $0.324_{\pm 0.001}$ & $27.70_{\pm 0.08}$ & $0.884_{\pm 0.026}$ & $0.093_{\pm 0.001}$ & $0.995_{\pm 0.007}$ \\
\midrule
300 & DiffusionNFT (EMA) & 2 & $3.587_{\pm 0.017}$ & $0.331_{\pm 0.001}$ & $27.40_{\pm 0.03}$ & $0.742_{\pm 0.012}$ & $0.110_{\pm 0.003}$ & $0.798_{\pm 0.000}$ \\
 & Renoised ART & 2 & $3.594_{\pm 0.024}$ & $0.323_{\pm 0.002}$ & $27.14_{\pm 0.01}$ & $0.838_{\pm 0.002}$ & $0.087_{\pm 0.002}$ & $1.028_{\pm 0.005}$ \\
 & ART & 2 & $3.552_{\pm 0.017}$ & $0.325_{\pm 0.000}$ & $27.51_{\pm 0.06}$ & $0.918_{\pm 0.013}$ & $0.086_{\pm 0.000}$ & $1.029_{\pm 0.031}$ \\
\midrule
400 & DiffusionNFT (EMA) & 2 & $3.643_{\pm 0.020}$ & $0.331_{\pm 0.001}$ & $27.45_{\pm 0.06}$ & $0.737_{\pm 0.014}$ & $0.110_{\pm 0.002}$ & $0.798_{\pm 0.001}$ \\
 & Renoised ART & 2 & $3.662_{\pm 0.037}$ & $0.323_{\pm 0.001}$ & $27.06_{\pm 0.26}$ & $0.849_{\pm 0.007}$ & $0.086_{\pm 0.002}$ & $1.046_{\pm 0.025}$ \\
 & ART & 2 & $3.411_{\pm 0.039}$ & $0.318_{\pm 0.000}$ & $27.40_{\pm 0.13}$ & $0.924_{\pm 0.044}$ & $0.084_{\pm 0.002}$ & $1.109_{\pm 0.032}$ \\
\midrule
500 & DiffusionNFT (EMA) & 2 & $3.671_{\pm 0.027}$ & $0.330_{\pm 0.001}$ & $27.55_{\pm 0.05}$ & $0.735_{\pm 0.013}$ & $0.109_{\pm 0.002}$ & $0.796_{\pm 0.001}$ \\
 & Renoised ART & 2 & $3.615_{\pm 0.002}$ & $0.320_{\pm 0.000}$ & $27.14_{\pm 0.24}$ & $0.899_{\pm 0.003}$ & $0.085_{\pm 0.001}$ & $1.060_{\pm 0.007}$ \\
 & ART & 2 & $3.457_{\pm 0.047}$ & $0.317_{\pm 0.003}$ & $26.76_{\pm 0.09}$ & $0.960_{\pm 0.019}$ & $0.084_{\pm 0.004}$ & $1.156_{\pm 0.008}$ \\
\bottomrule
\end{tabular}

\end{table*}

\begin{figure*}[t]
  \centering
  \includegraphics[width=0.8\linewidth]{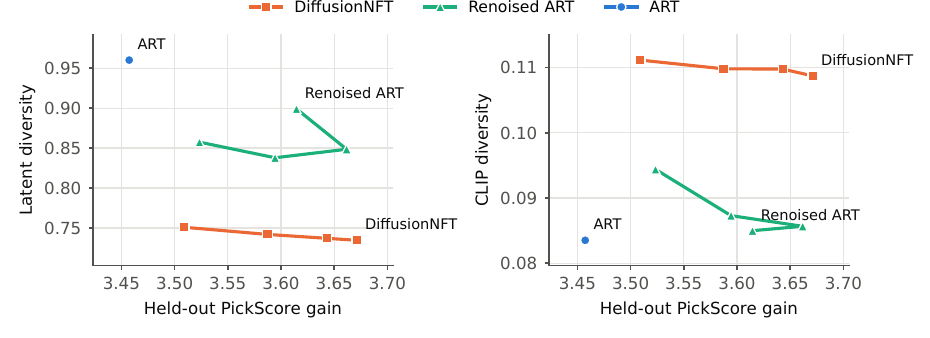}
  \caption{Held-out reward against the two diversity measures at paper scale, rollouts 200 to 500. The two panels rank the methods in opposite orders, which is why the paper does not rely on latent diversity alone.}
  \label{fig:paper-scale}
\end{figure*}

\begin{table*}[t]
  \centering\scriptsize\setlength{\tabcolsep}{3pt}
  \caption{Small scale after 150 rollouts (H100 cluster). ART-family rows use learning rate $1.5\times10^{-4}$ unless stated.}
  \label{tab:small}
  \begin{tabular}{lccccccc}
\toprule
Method & $n$ & $\Delta$PickScore & HPSv2.1 & CLIPScore & Div.\ latent & Div.\ CLIP & Drift \\
\midrule
DiffusionNFT (EMA) & 3 & $3.123_{\pm 0.009}$ & $0.324_{\pm 0.001}$ & $26.64_{\pm 0.08}$ & $0.765_{\pm 0.009}$ & $0.125_{\pm 0.001}$ & $0.796_{\pm 0.005}$ \\
Flow-GRPO-Fast (EMA) & 1 & $2.529$ & $0.311$ & $26.30$ & $0.775$ & $0.144$ & $0.699$ \\
ART & 3 & $3.019_{\pm 0.022}$ & $0.327_{\pm 0.002}$ & $26.96_{\pm 0.20}$ & $0.848_{\pm 0.019}$ & $0.108_{\pm 0.008}$ & $0.900_{\pm 0.036}$ \\
ART-Flash, lr $3\times10^{-4}$ & 3 & $2.102_{\pm 0.059}$ & $0.295_{\pm 0.001}$ & $25.57_{\pm 0.63}$ & $0.887_{\pm 0.079}$ & $0.132_{\pm 0.010}$ & $0.942_{\pm 0.047}$ \\
Renoised ART & 2 & $2.797_{\pm 0.064}$ & $0.320_{\pm 0.001}$ & $27.18_{\pm 0.12}$ & $0.907_{\pm 0.054}$ & $0.112_{\pm 0.001}$ & $0.966_{\pm 0.025}$ \\
Statewise shrinkage & 3 & $2.929_{\pm 0.045}$ & $0.321_{\pm 0.002}$ & $26.64_{\pm 0.18}$ & $0.811_{\pm 0.015}$ & $0.122_{\pm 0.003}$ & $0.850_{\pm 0.027}$ \\
Statewise schedule & 3 & $2.742_{\pm 0.058}$ & $0.318_{\pm 0.003}$ & $26.57_{\pm 0.04}$ & $0.900_{\pm 0.015}$ & $0.137_{\pm 0.004}$ & $0.869_{\pm 0.022}$ \\
Wiener filter & 3 & $2.912_{\pm 0.001}$ & $0.324_{\pm 0.002}$ & $26.35_{\pm 0.31}$ & $0.886_{\pm 0.027}$ & $0.101_{\pm 0.004}$ & $0.952_{\pm 0.023}$ \\
\bottomrule
\end{tabular}

\end{table*}

\begin{table*}[t]
  \centering\scriptsize\setlength{\tabcolsep}{3pt}
  \caption{Small scale, 300 rollouts (H100 cluster). A state baseline does not raise the final reward on this cluster.}
  \label{tab:long}
  \begin{tabular}{lccccccc}
\toprule
Method & $n$ & $\Delta$PickScore & HPSv2.1 & CLIPScore & Div.\ latent & Div.\ CLIP & Drift \\
\midrule
DiffusionNFT (EMA) & 3 & $3.290_{\pm 0.029}$ & $0.326_{\pm 0.002}$ & $26.89_{\pm 0.11}$ & $0.753_{\pm 0.004}$ & $0.120_{\pm 0.002}$ & $0.798_{\pm 0.007}$ \\
NFT + state baseline & 3 & $3.301_{\pm 0.008}$ & $0.325_{\pm 0.001}$ & $26.72_{\pm 0.12}$ & $0.746_{\pm 0.011}$ & $0.118_{\pm 0.003}$ & $0.785_{\pm 0.013}$ \\
NFT + state baseline, lr $4.5\times10^{-4}$ & 3 & $3.277_{\pm 0.035}$ & $0.323_{\pm 0.001}$ & $26.93_{\pm 0.22}$ & $0.735_{\pm 0.005}$ & $0.122_{\pm 0.002}$ & $0.782_{\pm 0.007}$ \\
DiffusionNFT, lr $4.5\times10^{-4}$ & 2 & $3.187_{\pm 0.023}$ & $0.322_{\pm 0.004}$ & $26.60_{\pm 0.20}$ & $0.722_{\pm 0.027}$ & $0.119_{\pm 0.004}$ & $0.790_{\pm 0.024}$ \\
\bottomrule
\end{tabular}

\end{table*}

\begin{table*}[t]
  \centering\scriptsize\setlength{\tabcolsep}{3pt}
  \caption{Screen of NFT variants (B200 cluster), two seeds per variant and four for NFT, at 200 and 300 rollouts.}
  \label{tab:screen}
  \begin{tabular}{llccccccc}
\toprule
Rollouts & Method & $n$ & $\Delta$PickScore & HPSv2.1 & CLIPScore & Div.\ latent & Div.\ CLIP & Drift \\
\midrule
200 & DiffusionNFT (EMA) & 4 & $3.146_{\pm 0.043}$ & $0.326_{\pm 0.001}$ & $26.85_{\pm 0.05}$ & $0.777_{\pm 0.018}$ & $0.121_{\pm 0.005}$ & $0.801_{\pm 0.007}$ \\
 & Continuous times & 2 & $3.167_{\pm 0.016}$ & $0.327_{\pm 0.000}$ & $26.67_{\pm 0.04}$ & $0.796_{\pm 0.014}$ & $0.125_{\pm 0.002}$ & $0.795_{\pm 0.006}$ \\
 & $K = 24$ & 2 & $3.071_{\pm 0.036}$ & $0.323_{\pm 0.000}$ & $26.55_{\pm 0.05}$ & $0.776_{\pm 0.013}$ & $0.121_{\pm 0.001}$ & $0.791_{\pm 0.009}$ \\
 & Endpoint replay & 2 & $3.029_{\pm 0.020}$ & $0.324_{\pm 0.000}$ & $26.83_{\pm 0.01}$ & $0.854_{\pm 0.042}$ & $0.126_{\pm 0.003}$ & $0.830_{\pm 0.017}$ \\
 & State baseline, automatic mask & 2 & $3.230_{\pm 0.000}$ & $0.325_{\pm 0.003}$ & $26.93_{\pm 0.09}$ & $0.762_{\pm 0.021}$ & $0.124_{\pm 0.003}$ & $0.780_{\pm 0.007}$ \\
 & $\beta = 0.5$ & 2 & $3.315_{\pm 0.000}$ & $0.326_{\pm 0.000}$ & $26.92_{\pm 0.02}$ & $0.723_{\pm 0.018}$ & $0.112_{\pm 0.005}$ & $0.819_{\pm 0.009}$ \\
 & $\beta = 2$ & 2 & $3.057_{\pm 0.047}$ & $0.322_{\pm 0.000}$ & $26.85_{\pm 0.16}$ & $0.780_{\pm 0.009}$ & $0.133_{\pm 0.000}$ & $0.757_{\pm 0.016}$ \\
\midrule
300 & DiffusionNFT (EMA) & 4 & $3.238_{\pm 0.046}$ & $0.327_{\pm 0.001}$ & $26.97_{\pm 0.04}$ & $0.765_{\pm 0.017}$ & $0.118_{\pm 0.004}$ & $0.802_{\pm 0.005}$ \\
 & Continuous times & 2 & $3.231_{\pm 0.036}$ & $0.325_{\pm 0.002}$ & $26.65_{\pm 0.07}$ & $0.776_{\pm 0.001}$ & $0.124_{\pm 0.004}$ & $0.790_{\pm 0.002}$ \\
 & $K = 24$ & 2 & $3.151_{\pm 0.082}$ & $0.324_{\pm 0.000}$ & $26.62_{\pm 0.06}$ & $0.764_{\pm 0.002}$ & $0.118_{\pm 0.001}$ & $0.803_{\pm 0.009}$ \\
 & Endpoint replay & 2 & $3.120_{\pm 0.006}$ & $0.325_{\pm 0.000}$ & $26.87_{\pm 0.09}$ & $0.852_{\pm 0.036}$ & $0.122_{\pm 0.003}$ & $0.821_{\pm 0.013}$ \\
 & State baseline, automatic mask & 2 & $3.304_{\pm 0.000}$ & $0.326_{\pm 0.003}$ & $26.93_{\pm 0.13}$ & $0.752_{\pm 0.021}$ & $0.122_{\pm 0.002}$ & $0.780_{\pm 0.003}$ \\
 & $\beta = 0.5$ & 2 & $3.420_{\pm 0.008}$ & $0.327_{\pm 0.001}$ & $27.17_{\pm 0.04}$ & $0.719_{\pm 0.024}$ & $0.108_{\pm 0.003}$ & $0.824_{\pm 0.009}$ \\
 & $\beta = 2$ & 2 & $3.095_{\pm 0.045}$ & $0.322_{\pm 0.000}$ & $26.99_{\pm 0.12}$ & $0.768_{\pm 0.014}$ & $0.132_{\pm 0.002}$ & $0.755_{\pm 0.011}$ \\
\bottomrule
\end{tabular}

\end{table*}

\begin{table}[t]
  \centering\scriptsize\setlength{\tabcolsep}{2.4pt}
  \caption{Training diagnostics at 50 rollouts (small scale, H100 cluster): 10-step normalized evaluation with the adapter as trained, mean over the seeds each variant has (two for NFT and the intervals, otherwise one). The main paper plots the main rows (Figure~5).}
  \label{tab:diag}
  \resizebox{\linewidth}{!}{\begin{tabular}{llllr}
\toprule
Variant & Adapter in rollouts & Trained states & Reward tilt & Eval \\
\midrule
Base model & -- & -- & -- & 0.762 \\
NFT & all & all & all & 0.864 \\
Tilt only at $t > 0.85$ & all & all & $t > 0.85$ & 0.857 \\
Rollouts gated at 0.96 & $t \le 0.96$ & all & all & 0.863 \\
Rollouts gated at 0.85 & $t \le 0.85$ & all & all & 0.830 \\
Tilt only at $t \le 0.85$ & all & all & $t \le 0.85$ & 0.730 \\
Interval $[0, 0.85]$ & $t \le 0.85$ & $t \le 0.85$ & $t \le 0.85$ & 0.738 \\
Interval $[0.3, 0.85]$ & $[0.3, 0.85]$ & $[0.3, 0.85]$ & $[0.3, 0.85]$ & 0.728 \\
Interval, lr $10^{-4}$ & $t \le 0.85$ & $t \le 0.85$ & $t \le 0.85$ & 0.748 \\
Interval, state baseline & $t \le 0.85$ & $t \le 0.85$ & $t \le 0.85$ & 0.788 \\
ART & all & visited & all & 0.861 \\
ART, interval & $t \le 0.85$ & visited & $t \le 0.85$ & 0.801 \\
\bottomrule
\end{tabular}
}
\end{table}

\begin{table}[t]
  \centering\scriptsize\setlength{\tabcolsep}{2.4pt}
  \caption{Rollout gating against late activation on plain NFT (small scale, H100 cluster). All rows are evaluated with the adapter off above $\tau$ except the first.}
  \label{tab:rollout}
  \resizebox{\linewidth}{!}{\begin{tabular}{lccrrrrr}
\toprule
Run & Rollouts & $n$ & $\Delta$Pick & HPS & Div. lat. & Div. CLIP & Drift \\
\midrule
NFT, full path & 300 & 5 & 3.262 & 0.325 & 0.751 & 0.120 & 0.795 \\
NFT, $\tau = 0.98$ & 300 & 5 & 3.203 & 0.324 & 0.860 & 0.138 & 0.664 \\
NFT, $\tau = 0.96$ & 300 & 5 & 3.102 & 0.320 & 0.922 & 0.153 & 0.588 \\
Rollouts gated, $\tau = 0.96$ & 150 & 3 & 3.036 & 0.323 & 0.847 & 0.134 & 0.695 \\
 & 200 & 3 & 3.111 & 0.325 & 0.834 & 0.128 & 0.706 \\
 & 300 & 3 & 3.181 & 0.325 & 0.818 & 0.124 & 0.713 \\
\bottomrule
\end{tabular}
}
\end{table}

\begin{table}[t]
  \centering\scriptsize\setlength{\tabcolsep}{2.4pt}
  \caption{NFT tuned on HPSv2.1 at $\beta = 1$ and $0.5$, with late activation on the same checkpoints (small scale, 300 rollouts, H100 cluster, two seeds per arm). $\Delta$Pick is not trained on.}
  \label{tab:hps-recipe}
  \resizebox{\linewidth}{!}{\begin{tabular}{llrrrrrr}
\toprule
 & Sampling & HPS & $\Delta$Pick & CLIP & Div.\ lat. & Div.\ CLIP & Drift \\
\midrule
$\beta = 1$ & Full path & 0.3509 & 2.028 & 23.61 & 0.899 & 0.111 & 0.869 \\
 & $\tau = 0.96$ & 0.3442 & 1.991 & 23.85 & 1.025 & 0.145 & 0.677 \\
 & $\tau = 0.93$ & 0.3366 & 1.933 & 24.01 & 1.067 & 0.164 & 0.577 \\
 & $\tau = 0.85$ & 0.3174 & 1.738 & 24.29 & 1.101 & 0.200 & 0.412 \\
$\beta = 0.5$ & Full path & 0.3558 & 2.044 & 23.64 & 0.879 & 0.101 & 0.898 \\
 & $\tau = 0.98$ & 0.3536 & 2.042 & 23.75 & 0.951 & 0.114 & 0.792 \\
 & $\tau = 0.96$ & 0.3504 & 2.032 & 23.84 & 0.998 & 0.126 & 0.715 \\
 & $\tau = 0.93$ & 0.3436 & 1.977 & 24.02 & 1.045 & 0.146 & 0.611 \\
\bottomrule
\end{tabular}
}
\end{table}

\begin{table}[t]
  \centering\scriptsize\setlength{\tabcolsep}{2.4pt}
  \caption{Late activation with classifier-free guidance at sampling (scale 4.5) on the paper-scale NFT adapters after 500 rollouts, which were trained without guidance (two seeds, H100 cluster). Drift is measured against the base model sampled with the same guidance.}
  \label{tab:cfg}
  \resizebox{\linewidth}{!}{\begin{tabular}{llrrrrrr}
\toprule
 & Sampling & PickScore & HPS & CLIP & Div.\ lat. & Div.\ CLIP & Drift \\
\midrule
No CFG & Base model & 19.74 & 0.2093 & 23.74 & 1.073 & 0.278 & 0.000 \\
 & Full path & 23.41 & 0.3303 & 27.55 & 0.735 & 0.109 & 0.796 \\
 & $\tau = 0.96$ & 23.28 & 0.3269 & 27.59 & 0.884 & 0.135 & 0.615 \\
 & $\tau = 0.85$ & 22.62 & 0.3050 & 27.30 & 1.010 & 0.195 & 0.378 \\
\midrule
CFG 4.5 & Base model & 21.70 & 0.2960 & 28.57 & 1.013 & 0.141 & 0.000 \\
 & Full path & 22.68 & 0.3249 & 29.35 & 0.943 & 0.080 & 0.999 \\
 & $\tau = 0.96$ & 22.69 & 0.3271 & 29.45 & 1.034 & 0.093 & 0.772 \\
 & $\tau = 0.85$ & 22.49 & 0.3210 & 29.42 & 1.022 & 0.112 & 0.448 \\
\bottomrule
\end{tabular}
}
\end{table}

\paragraph{Guidance.} With classifier-free guidance at sampling, the attribution has the same shape (Table~\ref{tab:cfg}). Late activation at $\tau = 0.96$ keeps all of NFT's gain over the guided base model ($101\%$; $99\%$ and $103\%$ on the two seeds), and recovers $20\%$ of the loss of CLIP diversity and removes $23\%$ of the drift; $\tau = 0.85$ keeps $81\%$ of the gain and recovers $53\%$ and removes $55\%$. Latent diversity under late activation exceeds the guided base model's, and HPSv2.1 is slightly higher at $\tau = 0.96$ than on the full path. Guidance halves the base model's CLIP diversity, and the NFT adapters, trained without it, score lower with guidance ($22.68$) than without ($23.41$), so guidance is not the better way to sample them.

\paragraph{Released Flow-GRPO adapter.} Flow-GRPO's authors released the SD3.5-M PickScore LoRA they trained with guidance 4.5 (rank 32, $\alpha = 64$, on the same attention projections as ours). We evaluate it with the same guidance, against the base model sampled with it: PickScore $23.30$ against $21.70$. Late activation at $\tau = 0.98$, $0.96$, $0.93$ and $0.85$ keeps $92\%$, $81\%$, $64\%$ and $40\%$ of the gain, recovers $21\%$, $39\%$, $58\%$ and $78\%$ of the loss of CLIP diversity and $39\%$, $57\%$, $75\%$ and $92\%$ of the loss of latent diversity, and removes $21\%$, $36\%$, $54\%$ and $75\%$ of the drift. CLIPScore rises from $29.00$ to $29.18$ at $\tau = 0.98$. This adapter receives more of its gain at high noise than NFT does under the same guidance, as Flow-GRPO-Fast does without guidance (main paper, Table~3); it is one training run.

\paragraph{Early collapse.} At paper scale, NFT at rollout 50 of 500 has $85\%$ of its final PickScore gain, $91\%$ of its CLIP-diversity loss and $97\%$ of its drift; at small scale the figures at rollout 50 of 300 are $83\%$, $86\%$ and $98\%$.

\paragraph{Prompt-level collapse.} On one seed at paper scale, the fraction of prompts whose 4 samples have CLIP diversity below $0.05$ is $0\%$ for the base model, $13\%$ for NFT and $25\%$ for both ART and renoised ART. The within-prompt standard deviation of PickScore falls from $0.69$ for the base model to $0.29$ for NFT and $0.22$ for ART.

\begin{figure}[t]
  \centering
  \includegraphics[width=\linewidth]{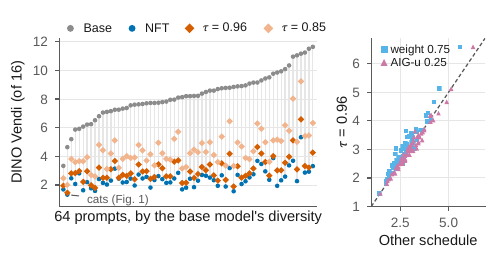}
  \caption{Diversity per prompt, 16 seeds for each of 64 held-out prompts, paper-scale NFT after 500 rollouts (mean of two training seeds). Left: DINO Vendi of every prompt, sorted by the base model's; gray lines show NFT's drop. Right: the same prompts paired, $\tau = 0.96$ against velocity weight $0.75$ and AIG-u at $p = 0.25$, which keep about the same share of the gain; points above the diagonal favor $\tau = 0.96$ (57 and 29 of 64).}
  \label{fig:perprompt}
\end{figure}

\paragraph{Per prompt.} The averages are not driven by a few prompts (Figure~\ref{fig:perprompt}). NFT lowers DINO Vendi on all 64 prompts for both seeds, to a median of $30\%$ of the base model's; the cats of the main paper's Fig.~1 are the most collapsed prompt on both seeds, from $4.65$ effective images to $1.32$ and $1.34$. For the two prompts of the main paper's Fig.~1, NFT keeps $29\%$ of their DINO Vendi (median $30\%$), and $\tau = 0.96$ recovers $4\%$ and $15\%$ of that loss (median $9\%$). With $\tau = 0.96$, DINO Vendi is above NFT's on 64 and 62 of the 64 prompts, and each prompt keeps a median of $95$--$96\%$ of its reward gain ($89$--$90\%$ at the 10th percentile). Prompts with fewer than two effective images fall from 15 and 11 under NFT to 4 and 5, and to none at $\tau = 0.85$, as for the base model. Paired with velocity weight $0.75$, which keeps $96$--$97\%$ of each prompt's gain, $\tau = 0.96$ has higher DINO Vendi on 57 and 59 prompts and higher latent diversity on all 64. Paired with AIG-u at $p = 0.25$, it has higher DINO Vendi on 27 and 30 prompts and higher latent diversity on all 64, the same tie as in the means.

\paragraph{Spectrum of the drift.} Splitting the same-noise drift by spatial frequency of the $64 \times 64$ latent is consistent with the high-noise adapter setting the layout (main paper, Fig.~2). On NFT, $65$--$66\%$ of the drift energy lies below $1/16$ cycles per latent pixel, four cycles across the image, which is the scale of objects and layout, and $11$--$12\%$ above $1/4$. The adapter alone above $t = 0.85$ produces $89\%$ of NFT's coarse drift energy on both seeds; alone below $t = 0.5$ it produces almost no drift, and more than half of that is fine. Late activation at $\tau = 0.96$ removes $51$--$52\%$ of the coarse energy and $14$--$15\%$ of the fine. Velocity weight $0.75$, at the same reward, removes $21\%$ and $13$--$14\%$, and AIG-u at $p = 0.25$ removes $45\%$ and $18\%$.

\begin{figure*}[t]
  \centering
  \includegraphics[width=\linewidth]{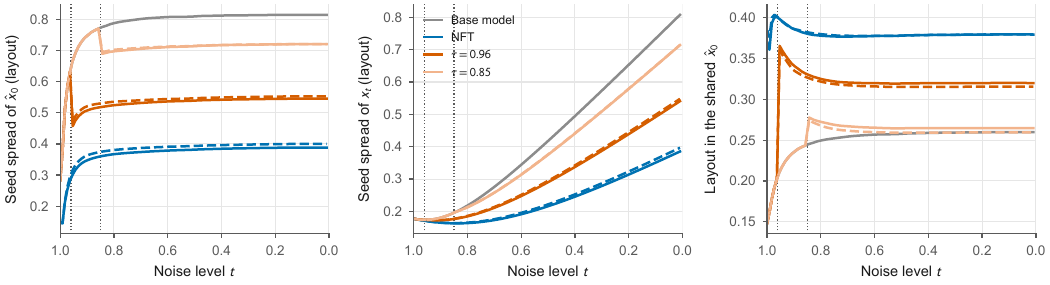}
  \caption{How the seeds of a prompt separate along the sampling path, at the layout scale ($8 \times 8$ block means of the latent), for 32 held-out prompts $\times$ 4 seeds; paper-scale NFT after 500 rollouts, training seeds 42 (solid) and 43 (dashed). Left: mean pairwise RMS distance between the seeds' endpoint predictions $\hat x_0 = x_t - t\,v$. Middle: the same for the states $x_t$. Right: layout content of the prediction the seeds share (their mean, each channel's spatial mean removed); a single final sample has about $0.44$. Dotted lines: $\tau = 0.96$ and $0.85$.}
  \label{fig:spread}
\end{figure*}

\paragraph{Seed spread along the path.} Figure~\ref{fig:spread} measures the account of the main paper's Sec.~4. Under both models the states of different seeds stay about as far apart over the first steps ($0.177$ at $t = 1$; $0.175$ for the base model and $0.168$ for NFT at $t = 0.93$), so pulling every seed toward a common prediction does not by itself explain the collapse. What differs is the prediction. At $t = 1$ the seeds' mean prediction carries $2.5$ times as much layout under NFT as under the base model ($0.37$--$0.39$ against $0.15$), and NFT's predictions stay about half as far apart across seeds as the base model's along the whole path ($0.33$--$0.34$ against $0.71$ at $t = 0.93$). The base model's states then separate ($0.41$ at $t \approx 0.5$, against $0.21$ for NFT), and its final samples end twice as far apart at this scale ($0.82$ against $0.39$--$0.40$). Under late activation the predictions start as the base model's and, once the adapter takes over, fall between the two ($0.49$--$0.50$ at $t = 0.93$ for $\tau = 0.96$); the final samples are $0.55$ apart at $\tau = 0.96$ and $0.72$ at $\tau = 0.85$. The first prediction and the final sample share their layout to a cosine of $0.80$ under NFT, $0.69$ under the base model and $0.64$ at $\tau = 0.96$, where the adapter changes the layout of the base model's first prediction.

\begin{table}[t]
  \centering\scriptsize\setlength{\tabcolsep}{2.6pt}
  \caption{AIG under both definitions of $t$, against late activation, on paper-scale NFT after 500 rollouts (two seeds, H100 cluster, 4 samples per prompt). At the same reward, AIG with $t$ as the noise level ($p = 0.25$, $0.5$) pairs with $\tau = 0.93$ and $0.85$; AIG-u ($t$ as the fraction of steps) at $p = 0.25$ pairs with $\tau = 0.96$, and at $p = 0.5$ lies between $\tau = 0.93$ and $0.90$. Late activation needs one network evaluation per step and both AIG variants $1.98$; times (ms per image) are from Table~\ref{tab:latency} where the schedule was timed. DINO diversity was not computed for $\tau = 0.90$.}
  \label{tab:aig}
  \begin{tabular}{lrrrrrrr}
\toprule
 & & & \multicolumn{3}{c}{Diversity} & & \\
\cmidrule(lr){4-6}
Sampling & $\Delta$Pick & HPS & Lat. & CLIP & DINO & Drift & ms \\
\midrule
\multicolumn{8}{l}{\emph{AIG, $t$ = noise level}} \\
AIG, $p = 0.25$ & 3.37 & 0.319 & 0.846 & 0.151 & 0.280 & 0.562 & -- \\
AIG, $p = 0.5$ & 2.80 & 0.299 & 0.928 & 0.193 & 0.373 & 0.395 & -- \\
\multicolumn{8}{l}{\emph{AIG-u, $t$ = fraction of steps}} \\
AIG-u, $p = 0.25$ & 3.53 & 0.325 & 0.821 & 0.134 & 0.246 & 0.629 & 1382 \\
AIG-u, $p = 0.5$ & 3.27 & 0.316 & 0.880 & 0.160 & 0.301 & 0.512 & -- \\
\multicolumn{8}{l}{\emph{Late activation}} \\
$\tau = 0.96$ & 3.54 & 0.327 & 0.884 & 0.135 & 0.248 & 0.615 & 707 \\
$\tau = 0.93$ & 3.37 & 0.321 & 0.944 & 0.154 & 0.292 & 0.525 & -- \\
$\tau = 0.90$ & 3.22 & 0.316 & 0.971 & 0.167 & -- & 0.473 & -- \\
$\tau = 0.85$ & 2.87 & 0.305 & 1.010 & 0.195 & 0.373 & 0.378 & 734 \\
\bottomrule
\end{tabular}

\end{table}

\paragraph{Rollout gating.} Gating the rollouts during training is a natural alternative, since NFT accepts endpoints from any sampler. It gave no gain (Table~\ref{tab:rollout}): at 300 rollouts, rollouts gated at $t \le 0.96$ reach $+3.18$ with CLIP diversity $0.124$ (three seeds), and late activation on plain NFT at $\tau = 0.98$ reaches $+3.20$ with $0.138$ (five seeds, same cluster).

\paragraph{Interval training variants.} These complement the main paper's Sec.~6.4 (Figure~5, normalized reward at 50 rollouts: base model $0.76$, NFT $0.86$). A state baseline, which cancels the consistency term of the NFT minimizer, partly rescues interval training ($0.79$), which suggests that the term turns harmful when the base model above the interval no longer matches the renoised endpoints. ART, whose target needs no such consistency, learns under an interval more slowly than NFT without one ($0.80$ \vs $0.86$).

\paragraph{Screened NFT variants.} We screened NFT variants on the B200 cluster against four NFT seeds, with a rule fixed before any variant had a held-out result: both seeds above the NFT mean at rollouts 200 and 300 and a mean lead of at least $+0.05$ (Table~\ref{tab:screen}). Continuous training times ($+0.007$), $K = 24$ ($-0.081$) and endpoint replay ($-0.118$) do not pass. A self-calibrating state baseline passes on four seeds ($+0.107$, 2.2 standard errors), but a variant of it leads by only $+0.011$ on three seeds on the H100 cluster (Table~\ref{tab:long}), at $37\%$ more compute per rollout. Renoising ART's training states reaches a PickScore similar to NFT's at paper scale (rollouts 200--400; Table~\ref{tab:paper}) with $13$--$15\%$ higher latent diversity but $15$--$22\%$ lower CLIP diversity and $22$--$33\%$ more drift; latent diversity alone would rank it above NFT (Figure~\ref{fig:paper-scale}), which is why the paper reports perceptual diversity throughout.

\begin{table}[t]
  \centering\scriptsize\setlength{\tabcolsep}{2.4pt}
  \caption{Sampling cost on one H100: the 40-step ODE alone for 8 prompts $\times$ 4 seeds per schedule, paper-scale NFT seed 42 after 500 rollouts. Evaluations are network calls per step, counted at the transformer. Indented rows swap in precomputed merged weights at $\tau$ instead of disabling the adapter.}
  \label{tab:latency}
  \resizebox{\linewidth}{!}{\begin{tabular}{lrrr}
\toprule
Sampling & Evaluations / step & ms / image & vs.\ $\tau = 0.96$ \\
\midrule
Adapter merged into the weights & 1.00 & 607 & 0.86 \\
Adapter on the full path & 1.00 & 691 & 0.98 \\
Base model (adapter disabled) & 1.00 & 816 & 1.15 \\
\midrule
Late activation, $\tau = 0.98$ & 1.00 & 700 & 0.99 \\
Late activation, $\tau = 0.96$ & 1.00 & 707 & 1.00 \\
Late activation, $\tau = 0.85$ & 1.00 & 734 & 1.04 \\
\quad merged at $\tau = 0.98$ & 1.00 & 608 & 0.86 \\
\quad merged at $\tau = 0.96$ & 1.00 & 608 & 0.86 \\
\quad merged at $\tau = 0.85$ & 1.00 & 608 & 0.86 \\
\midrule
Velocity weight $0.75$ & 2.00 & 1405 & 1.99 \\
AIG-u, $p = 0.25$ & 1.98 & 1382 & 1.96 \\
Ramp $0.93$--$0.99$ & 1.15 & 804 & 1.14 \\
\midrule
LoRA scale $0.75$ & 1.00 & 698 & 0.99 \\
AIG-u on LoRA scale, $p = 0.25$ & 1.00 & 698 & 0.99 \\
\bottomrule
\end{tabular}
}
\end{table}

\paragraph{Sampling cost.} Table~\ref{tab:latency} times the ODE without text encoding, decoding or scoring, after one warm-up prompt per schedule; the whole list ran twice, and we report the second round (the first is within $5\%$ of it). Every one-pass schedule, late activation and both LoRA-scale schedules, costs within $6\%$ of the adapter on the full path, while mixing two velocities costs $2.0\times$ as much as late activation; the ramp evaluates both models only inside its band. Disabling the adapter through PEFT costs about 12\,ms per network call at this batch of four (the base-model row), which late activation pays on each of its base-model steps, and the unmerged LoRA itself costs $14\%$ over merged weights. Merging the LoRA once removes both costs: with the merged weights computed once and swapped in at $\tau$ (indented rows), late activation takes $608$\,ms at every $\tau$, the time of merged weights ($607$\,ms), and gives the same scores as the unmerged schedule (at $\tau = 0.96$ on seed 42, 256 prompts: PickScore $23.303$ against $23.305$, and HPSv2.1, CLIPScore, both diversities and drift within $0.001$). A schedule that changes $s$ at every step cannot be merged once.

\paragraph{AIG.} Table~\ref{tab:aig} collects the comparison of the main paper's Sec.~6.2. With $t$ as the noise level, late activation at the same reward has higher latent diversity ($0.944$ against $0.846$ at $+3.37$; $1.010$ against $0.928$ near $+2.8$), similar CLIP and DINO diversity, and less drift. With $t$ as the fraction of steps, AIG-u at $p = 0.25$ and $\tau = 0.96$ have about the same reward ($+3.53$ and $+3.54$) and CLIP and DINO diversity within $0.002$; late activation has higher latent diversity ($0.884$ against $0.821$), slightly less drift, and about half the sampling time. Against AIG-u, the advantage of late activation is therefore latent diversity, drift and cost, not perceptual diversity.

\paragraph{Schedule comparisons in numbers.} These are the values behind the main paper's Sec.~6.2 and 6.5. At the reward of velocity weight $0.75$ ($+3.53$) and of early stopping at rollout 200 ($+3.51$), $\tau = 0.96$ ($+3.54$) has drift $0.615$ \vs $0.715$ and $0.799$, and HPSv2.1 $0.327$ \vs $0.325$ and $0.330$. The linear ramp of the adapter weight over $[0.93, 0.99]$ reaches $+3.56$ with CLIP diversity $0.133$ and latent diversity $0.864$. On the LoRA weights, a constant $s = 0.9$ reaches $+3.60$, $0.113$ and $0.750$ (against $+3.62$, $0.124$ and $0.828$ for $\tau = 0.98$), the AIG-u schedule with $p = 0.25$ reaches $+3.44$, $0.132$ and $0.856$ (against $+3.54$, $0.135$ and $0.884$ for $\tau = 0.96$), and the ramp of $s$ over $[0.93, 0.99]$ reaches $+3.52$, $0.133$ and $0.889$. With 16 seeds per prompt and standard errors over prompts, $\tau = 0.96$ paired with AIG-u at $p = 0.25$ has reward $+0.018 \pm 0.010$ and latent diversity $+0.065 \pm 0.003$, with CLIP and DINO diversity and both Vendi scores within one standard error; paired with velocity weight $0.75$ it has reward $-0.007 \pm 0.016$ and is ahead on all five diversity measures, by $0.23 \pm 0.03$ on DINO Vendi. With ten training seeds per arm (H100 cluster), the reward cost of late activation, paired over seeds, is $0.044 \pm 0.004$, $0.121 \pm 0.006$ and $0.283 \pm 0.010$ at $\beta = 0.5$ for $\tau = 0.98$, $0.96$ and $0.93$, against $0.056 \pm 0.006$, $0.157 \pm 0.007$ and $0.330 \pm 0.012$ at $\beta = 1$.

\begin{table*}[t]
  \centering\scriptsize\setlength{\tabcolsep}{3pt}
  \caption{Paired differences at matched reward, paper-scale NFT after 500 rollouts: late activation minus each schedule it is compared with in the main paper's Sec.~6.2, for each training seed, as the mean over held-out prompts with a 95\% bootstrap interval over prompts. Every schedule sees the same noise for each prompt and seed. Top: 256 prompts $\times$ 4 seeds; bottom: 64 prompts $\times$ 16 seeds. Drift: lower is better.}
  \label{tab:matched-ci}
  \resizebox{\linewidth}{!}{\begin{tabular}{llrrrr}
\toprule
Late activation \vs & Seed & $\Delta$Pick & $\Delta$Div.\ CLIP & $\Delta$Div.\ latent & $\Delta$Drift \\
\midrule
Weight $0.75$ ($\tau = 0.96$) & 42 & $+0.02$ [$-0.01$, $+0.05$] & $+0.008$ [$+0.004$, $+0.012$] & $+0.130$ [$+0.119$, $+0.142$] & $-0.103$ [$-0.114$, $-0.092$] \\
 & 43 & $+0.01$ [$-0.02$, $+0.03$] & $+0.009$ [$+0.004$, $+0.013$] & $+0.133$ [$+0.122$, $+0.145$] & $-0.096$ [$-0.107$, $-0.086$] \\
Rollout 200 ($\tau = 0.96$) & 42 & $+0.03$ [$-0.01$, $+0.06$] & $+0.024$ [$+0.019$, $+0.029$] & $+0.136$ [$+0.120$, $+0.152$] & $-0.189$ [$-0.204$, $-0.175$] \\
 & 43 & $+0.04$ [$0.00$, $+0.07$] & $+0.023$ [$+0.018$, $+0.028$] & $+0.130$ [$+0.117$, $+0.145$] & $-0.179$ [$-0.191$, $-0.168$] \\
AIG-u, $p = 0.25$ ($\tau = 0.96$) & 42 & $+0.02$ [$0.00$, $+0.04$] & $+0.001$ [$-0.003$, $+0.004$] & $+0.061$ [$+0.056$, $+0.067$] & $-0.016$ [$-0.021$, $-0.012$] \\
 & 43 & $+0.01$ [$-0.01$, $+0.04$] & $0.000$ [$-0.004$, $+0.004$] & $+0.066$ [$+0.060$, $+0.072$] & $-0.012$ [$-0.017$, $-0.008$] \\
LoRA scale $0.9$ ($\tau = 0.98$) & 42 & $+0.02$ [$0.00$, $+0.04$] & $+0.012$ [$+0.008$, $+0.015$] & $+0.076$ [$+0.065$, $+0.087$] & $-0.097$ [$-0.107$, $-0.087$] \\
 & 43 & $+0.01$ [$-0.01$, $+0.04$] & $+0.010$ [$+0.006$, $+0.013$] & $+0.081$ [$+0.071$, $+0.093$] & $-0.094$ [$-0.104$, $-0.086$] \\
AIG-u on LoRA, $p = 0.25$ ($\tau = 0.96$) & 42 & $+0.11$ [$+0.08$, $+0.14$] & $+0.003$ [$0.000$, $+0.007$] & $+0.024$ [$+0.017$, $+0.032$] & $-0.054$ [$-0.060$, $-0.049$] \\
 & 43 & $+0.10$ [$+0.07$, $+0.13$] & $+0.003$ [$-0.002$, $+0.008$] & $+0.031$ [$+0.024$, $+0.038$] & $-0.055$ [$-0.059$, $-0.050$] \\
\bottomrule
\end{tabular}
}\\[4pt]
  \resizebox{\linewidth}{!}{\begin{tabular}{llrrrrrr}
\toprule
Late activation \vs & Seed & $\Delta$Pick & $\Delta$Div.\ latent & $\Delta$Div.\ CLIP & $\Delta$Div.\ DINO & $\Delta$Vendi CLIP & $\Delta$Vendi DINO \\
\midrule
Weight $0.75$ & 42 & $0.00$ [$-0.04$, $+0.03$] & $+0.135$ [$+0.120$, $+0.150$] & $+0.007$ [$+0.003$, $+0.012$] & $+0.022$ [$+0.017$, $+0.028$] & $+0.05$ [$+0.02$, $+0.09$] & $+0.21$ [$+0.15$, $+0.27$] \\
 & 43 & $-0.01$ [$-0.04$, $+0.02$] & $+0.132$ [$+0.119$, $+0.145$] & $+0.009$ [$+0.005$, $+0.014$] & $+0.026$ [$+0.020$, $+0.033$] & $+0.07$ [$+0.03$, $+0.11$] & $+0.25$ [$+0.18$, $+0.32$] \\
AIG-u, $p = 0.25$ & 42 & $+0.02$ [$0.00$, $+0.05$] & $+0.065$ [$+0.058$, $+0.071$] & $0.000$ [$-0.004$, $+0.004$] & $-0.001$ [$-0.004$, $+0.003$] & $-0.01$ [$-0.03$, $+0.03$] & $-0.03$ [$-0.07$, $+0.01$] \\
 & 43 & $+0.01$ [$-0.01$, $+0.04$] & $+0.065$ [$+0.058$, $+0.072$] & $+0.001$ [$-0.003$, $+0.004$] & $+0.003$ [$-0.001$, $+0.007$] & $0.00$ [$-0.03$, $+0.02$] & $+0.01$ [$-0.03$, $+0.04$] \\
AIG-u on LoRA, $p = 0.25$ & 42 & $+0.12$ [$+0.08$, $+0.16$] & $+0.031$ [$+0.021$, $+0.041$] & $+0.004$ [$-0.002$, $+0.009$] & $+0.011$ [$+0.006$, $+0.017$] & $+0.03$ [$-0.02$, $+0.08$] & $+0.12$ [$+0.06$, $+0.17$] \\
 & 43 & $+0.11$ [$+0.07$, $+0.15$] & $+0.038$ [$+0.029$, $+0.049$] & $+0.004$ [$-0.001$, $+0.010$] & $+0.009$ [$+0.004$, $+0.015$] & $+0.03$ [$-0.02$, $+0.07$] & $+0.08$ [$+0.03$, $+0.15$] \\
\bottomrule
\end{tabular}
}
\end{table*}

\begin{table}[t]
  \centering\scriptsize\setlength{\tabcolsep}{2.4pt}
  \caption{All schedules evaluated with 16 seeds for each of the first 64 held-out prompts (the main paper's Table~2 shows those at about the reward of $\tau = 0.96$), paper-scale NFT after 500 rollouts, two seeds. Vendi ranges over $[1, 16]$. The last two rows scale the LoRA weights.}
  \label{tab:s16-all}
  \resizebox{\linewidth}{!}{\begin{tabular}{lrrrrrr}
\toprule
 & & \multicolumn{3}{c}{Diversity} & \multicolumn{2}{c}{Vendi} \\
\cmidrule(lr){3-5} \cmidrule(lr){6-7}
Sampling & $\Delta$Pick & Lat. & CLIP & DINO & CLIP & DINO \\
\midrule
Base model & 0.000 & 1.073 & 0.275 & 0.586 & 3.45 & 8.24 \\
\midrule
Full path & 3.377 & 0.729 & 0.097 & 0.185 & 1.70 & 2.48 \\
$\tau = 0.98$ & 3.312 & 0.823 & 0.110 & 0.217 & 1.80 & 2.78 \\
$\tau = 0.96$ & 3.221 & 0.881 & 0.123 & 0.243 & 1.90 & 3.04 \\
$\tau = 0.93$ & 3.032 & 0.942 & 0.144 & 0.282 & 2.08 & 3.49 \\
$\tau = 0.85$ & 2.563 & 1.009 & 0.182 & 0.359 & 2.45 & 4.48 \\
\midrule
AIG-u, $p = 0.25$ & 3.203 & 0.817 & 0.123 & 0.241 & 1.90 & 3.05 \\
AIG-u, $p = 0.5$ & 2.961 & 0.879 & 0.148 & 0.294 & 2.12 & 3.65 \\
Weight $0.75$ & 3.228 & 0.748 & 0.115 & 0.218 & 1.84 & 2.81 \\
Weight $0.5$ & 2.808 & 0.794 & 0.150 & 0.290 & 2.14 & 3.63 \\
\midrule
LoRA scale $0.75$ & 3.129 & 0.774 & 0.109 & 0.212 & 1.80 & 2.74 \\
AIG-u on LoRA, $p = 0.25$ & 3.107 & 0.847 & 0.119 & 0.232 & 1.87 & 2.94 \\
\bottomrule
\end{tabular}
}
\end{table}

\paragraph{Paired intervals.} Table~\ref{tab:matched-ci} gives the uncertainty of these comparisons over prompts; variation across training runs shows in the two seeds. With 4 seeds per prompt, $\tau = 0.96$ has the reward of velocity weight $0.75$, early stopping at rollout 200 and AIG-u ($p = 0.25$), the interval including zero on both seeds except early stopping on seed 43, where late activation is $0.04$ ahead. Against the first two its CLIP and latent diversity are higher and its drift lower, every interval excluding zero; against AIG-u, CLIP diversity is level (within $\pm 0.004$) while latent diversity is higher and drift lower. On the LoRA weights, $\tau = 0.98$ is ahead of a constant scale $0.9$ in CLIP and latent diversity and drift on both seeds and in reward on seed 42, while on seed 43 the reward interval includes zero; $\tau = 0.96$ is ahead of AIG-u on the LoRA weights in reward, latent diversity and drift, with CLIP diversity within its interval of zero. With 16 seeds per prompt, all five diversity measures are higher than with velocity weight $0.75$ at matched reward; against AIG-u the four perceptual ones are level and latent diversity higher; against AIG-u on the LoRA weights, latent and DINO diversity and DINO Vendi are higher, and both CLIP measures are within their intervals of zero.

\paragraph{LoRA scaling.} The one-pass schedules multiply PEFT's per-layer LoRA scale by $s(t)$ at each step, which gives $\theta_{\text{base}} + s\,\Delta\theta$, and disable the adapter where $s = 0$. They use the same weight functions as the velocity schedules. At $s = 1$ this reproduces the plain adapter exactly on 8 prompts, on every metric. The velocity gate with the adapter on everywhere or nowhere reproduces the plain evaluation and the base model on all 256 prompts (seed 42).

\section{Three extensions that did not help}
\label{sec:negative}
After fixing the method of the main paper, we tested three extensions of it, each with two training seeds (42 and 43) and a rule fixed before any of its held-out results, as for the screened variants of Sec.~\ref{sec:more}. None passed (Table~\ref{tab:negative}), so the main paper keeps $\beta = 0.5$ with a fixed $\tau$. Each result bears on where the adapter should act.

\begin{table}[t]
  \centering\scriptsize\setlength{\tabcolsep}{2.4pt}
  \caption{Three extensions against rules fixed before their held-out results, two training seeds each; none passes. Adaptive $\tau$: CLIP diversity at the same reward relative to the fixed-$\tau$ curve of the same checkpoint (paper-scale NFT after 500 rollouts, range over $\kappa = 0.4$ to $0.7$). Gate-aware fine-tuning: $\Delta$Pick against the same warm start fine-tuned without the gate, both sampled at the same $\tau$ (small scale, H100 cluster). Noise-split tilt: $\Delta$Pick against the mean of the four $\beta = 0.5$ seeds of the main paper's Table~4 at $\tau = 0.98$ / $0.96$ (small scale, 300 rollouts, B200 cluster).}
  \label{tab:negative}
  \begin{tabular}{llrr}
  \toprule
  Extension & Rule & Seed 42 & Seed 43 \\
  \midrule
  Adaptive $\tau$ & CLIP div.\ $\ge +3\%$ & $-0.1$ to $+1.6\%$ & $-3.0$ to $+0.9\%$ \\
  Gate-aware, $\tau = 0.85$ & $\Delta$Pick $\ge +0.05$ & $-4.35$ & $-1.23$ \\
  Gate-aware, $\tau = 0.93$ & $\Delta$Pick $\ge +0.05$ & $-5.34$ & $-0.65$ \\
  Split, $\beta = 0.25$ & $\Delta$Pick $\ge +0.05$ & $-0.10$ / $-0.09$ & $-0.10$ / $-0.09$ \\
  Split, $\beta = 0.5$ & $\Delta$Pick $\ge +0.05$ & $-0.02$ / $-0.02$ & $-0.09$ / $-0.11$ \\
  \bottomrule
  \end{tabular}
\end{table}

\paragraph{Adaptive $\tau$.} The best $\tau$ differs between prompts, and consistently so. On the three paper-scale NFT seeds, the per-prompt gain in CLIP diversity at $\tau = 0.96$, $0.93$ and $0.85$ correlates across seeds at $0.36$, $0.51$ and $0.63$, and a per-prompt $\tau$ chosen on two seeds raises CLIP diversity on the third by $3$--$6\%$ over a fixed $\tau$ at the same reward. To find such a $\tau$ during sampling, we switched the adapter on per sample at the first step where its coarse endpoint prediction ($8 \times 8$ block means of $\hat x_0$) lies within a relative distance $\kappa$ of the base model's, and at $t = 0.85$ at the latest; until the switch, each step evaluates both models. The rule asked for CLIP diversity $3\%$ above the fixed-$\tau$ curve of the same checkpoint at the same reward, on both seeds. With $\kappa$ from $0.4$ to $0.7$ (mean switch at $t = 0.93$ to $0.98$), every point lies between $-3.0\%$ and $+1.6\%$ of the curve, and on small-scale NFT at $\beta = 1$ and $0.5$ ($\kappa = 0.5$ and $0.6$) between $-1.7\%$ and $+1.0\%$. The switch hardly varies between prompts (standard deviation $0.010$--$0.029$, about one step of the grid) and correlates only weakly with a prompt's CLIP gain ($-0.06$ to $-0.22$): agreement shows when the layout is settled, not which prompts gain from a late switch. The base model's own CLIP diversity on a prompt predicts that gain better ($+0.31$ to $+0.45$), yet giving $\tau = 0.98$ to the less diverse half of the prompts and $0.93$ to the rest gains only $0.7$--$2.1\%$, and two-group policies chosen on one seed gain at most $2.1\%$ on the others. The headroom is real, but it rests on prompt-specific information that these simple signals do not carry.

\paragraph{Gate-aware fine-tuning.} Late activation samples with an adapter trained for the full path. Fine-tuning it for the gated sampler might recover the reward it gives up at low $\tau$. We warm-started from the small-scale $\beta = 0.5$ runs at rollout 300 (their evaluation EMA, with fresh optimizer and EMA schedules) and trained 50 more rollouts with the base model above $\tau$ in rollouts and the loss only at $t \le \tau$, for $\tau = 0.85$ and $0.93$; the control continued the same runs without the gate. The rule asked for $+0.05$ reward over the control at the same $\tau$, with CLIP diversity at most $3\%$ lower. Gated fine-tuning instead lowered the reward on both seeds, by $0.65$ to $5.3$ (Table~\ref{tab:negative}). On seed 42 the training reward fell by about $4.5$ within $8$--$15$ rollouts and the gradient norm rose to $0.8$--$0.97$, against $0.01$ for the control. This is the failure of interval training in the main paper's Sec.~6.4 (and of the interval variants in Sec.~\ref{sec:more}), now from a trained adapter: without the high-noise states, NFT's update does not merely weaken but damages the adapter, so training needs these steps even where sampling does not use them. The control itself gained little from 50 more rollouts ($+0.04$ and $+0.01$) and lost $13\%$ and $7\%$ of its CLIP diversity.

\paragraph{Noise-split tilt.} NFT's tilt scales with the advantage divided by $\beta$, so halving the advantage on the 4 of 10 rollout steps above $t = 0.85$ doubles the effective $\beta$ there. If the stronger tilt of $\beta = 0.5$ paid off only where late activation uses the adapter, a split tilt could keep its reward while weakening it at high noise, or strengthen it further below. We trained $\beta = 0.25$ with this halving (about $0.5$ above $t = 0.85$) and $\beta = 0.5$ with it (about $1$ above) for 300 rollouts on the B200 cluster, against the four $\beta = 0.5$ seeds of the main paper's Table~4. The rule asked for $+0.05$ reward over $\beta = 0.5$ at $\tau = 0.98$ and $0.96$, on both seeds. Neither arm passed, and each follows its tilt below $t = 0.85$ more than the one above. The first stays close to $\beta = 0.25$ everywhere ($+0.02$ over it at both $\tau$) and has $2$--$16\%$ lower CLIP diversity than $\beta = 0.5$ at the same reward. The second stays close to $\beta = 0.5$ ($-0.02$ and $-0.09$ at $\tau = 0.98$, against $-0.20$ for $\beta = 1$), with its two seeds on opposite sides of the $\beta = 0.5$ curve ($+5$ to $+7\%$ and $-4$ to $-7\%$). This agrees with the main paper's Sec.~6.5: the extra reward of the stronger tilt is not earned in the steps late activation removes, so moving tilt between noise ranges gains nothing over $\beta = 0.5$ everywhere.

\section{Qualitative results}
\label{sec:qual}
Figures~\ref{fig:all16-0}--\ref{fig:all16-3} show all 16 prompts whose images were saved during evaluation, in evaluation order, with no selection. Each block has four rows (base model, NFT after 500 rollouts at paper scale, late activation at $\tau = 0.96$, at $\tau = 0.85$) and four seeds per row, with the same noise in every row.

\begin{figure*}[t]
  \centering
  \includegraphics[width=\linewidth]{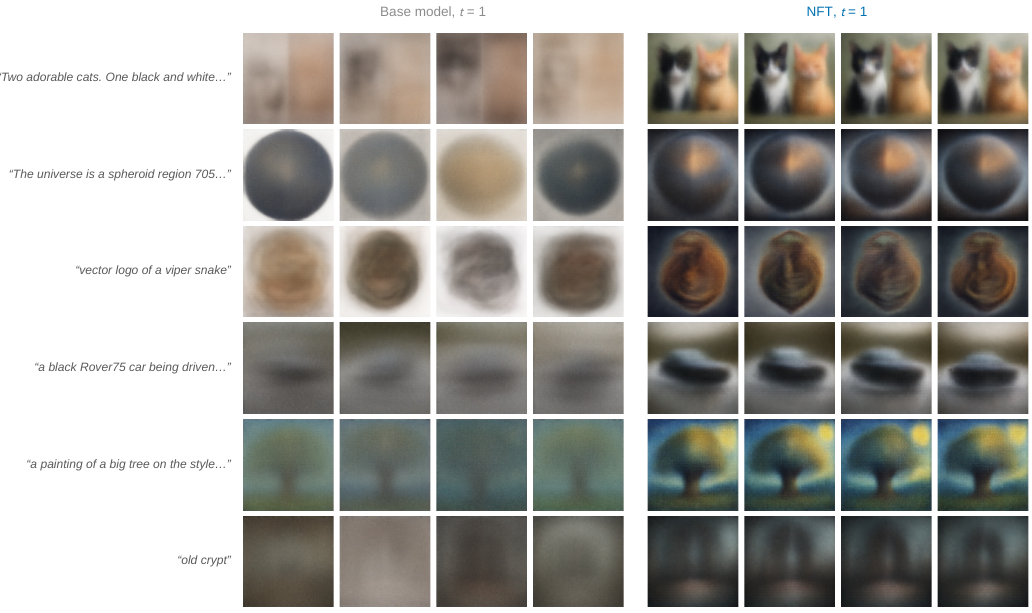}
  \caption{Endpoint prediction $\hat x_0 = x_1 - v(x_1, 1)$ at pure noise, the first of the 40 sampling steps, from the same noise for four seeds, for all six prompts whose sampling paths we rendered (paper-scale NFT after 500 rollouts, training seed 42). The base model's prediction is a blur; NFT's already shows the layout of its final samples (Figures~\ref{fig:all16-0}--\ref{fig:all16-3}) and is nearly the same for every seed. Late activation at any $\tau < 1$ makes this prediction with the base model.}
  \label{fig:first-step}
\end{figure*}

\begin{figure*}[p]
  \centering
  \includegraphics[width=\linewidth,height=0.86\textheight,keepaspectratio]{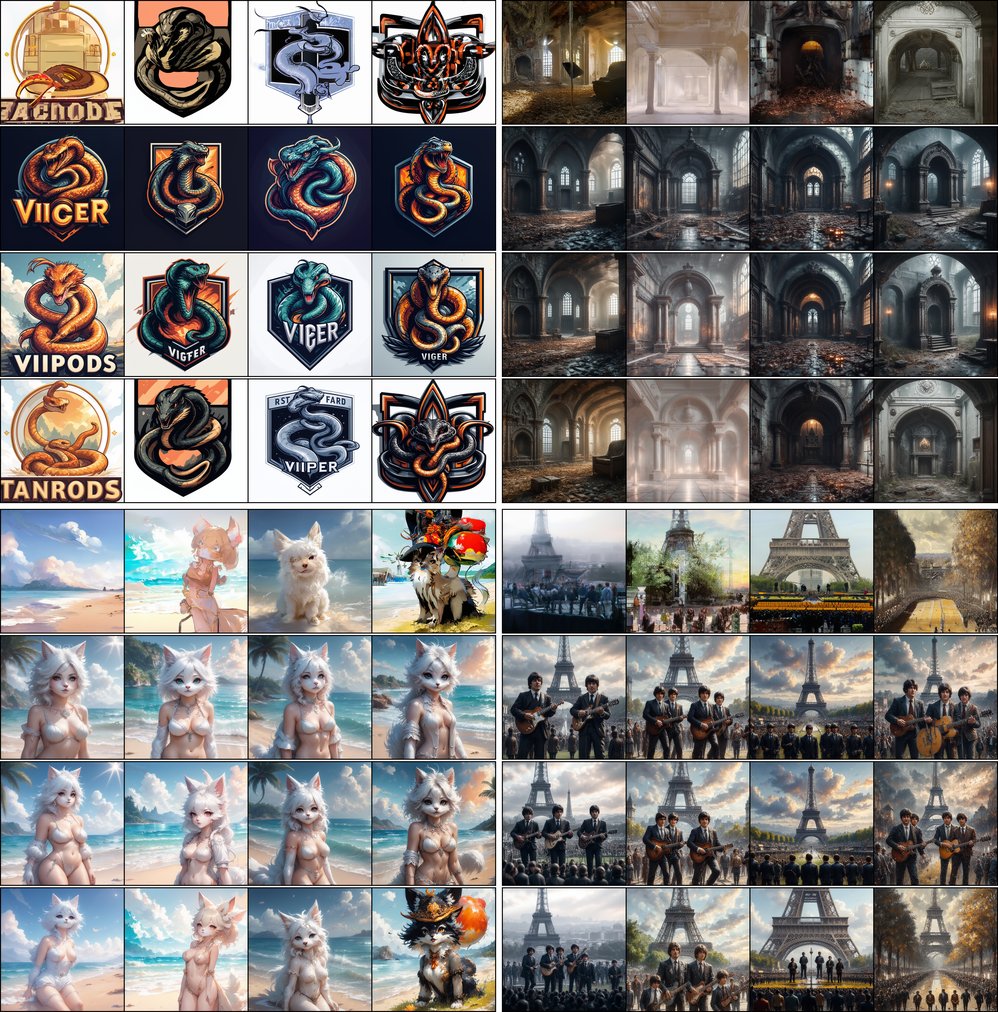}
  \caption{Saved prompts 1--4, left to right and top to bottom: ``vector logo of a viper snake''; ``old crypt, vintage, hyperrealistic, glowing, abandoned''; ``Cute female furry on the beach, digital art''; ``The beatles playing in Champ de Mars in Paris, the eiffel tower, highly detailed, a lot of people\ldots''. Rows within each block: base model; NFT after 500 rollouts; late activation at $\tau = 0.96$; at $\tau = 0.85$.}
  \label{fig:all16-0}
\end{figure*}

\begin{figure*}[p]
  \centering
  \includegraphics[width=\linewidth,height=0.86\textheight,keepaspectratio]{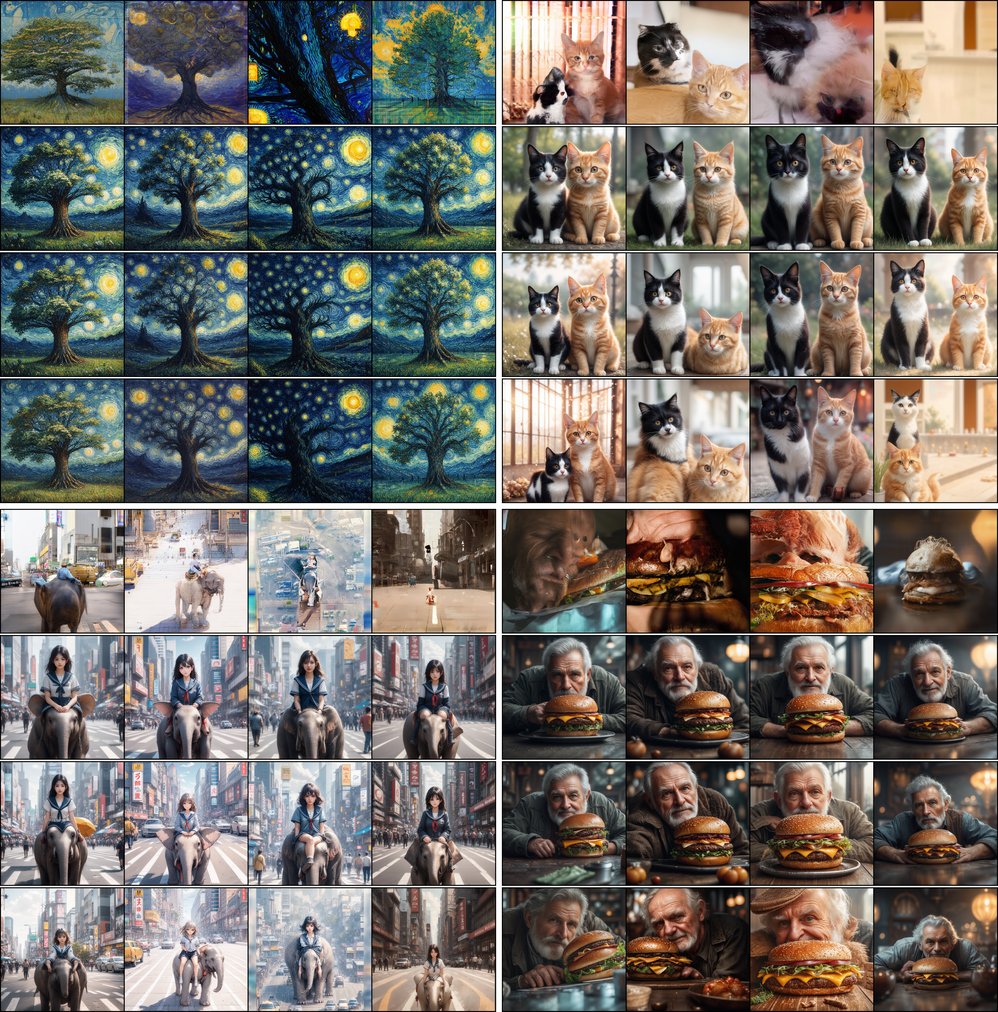}
  \caption{Saved prompts 5--8, left to right and top to bottom: ``a painting of a big tree on the style of vincent Van gogh''; ``Two adorable cats. One black and white cat and one orange tabby''; ``The bustling streets of Tokyo, crossroads, wide-angle view, a girl in a sailor's suit\ldots''; ``old man resting head on juicy cheeseburger\ldots''. Rows within each block: base model; NFT after 500 rollouts; late activation at $\tau = 0.96$; at $\tau = 0.85$.}
  \label{fig:all16-1}
\end{figure*}

\begin{figure*}[p]
  \centering
  \includegraphics[width=\linewidth,height=0.86\textheight,keepaspectratio]{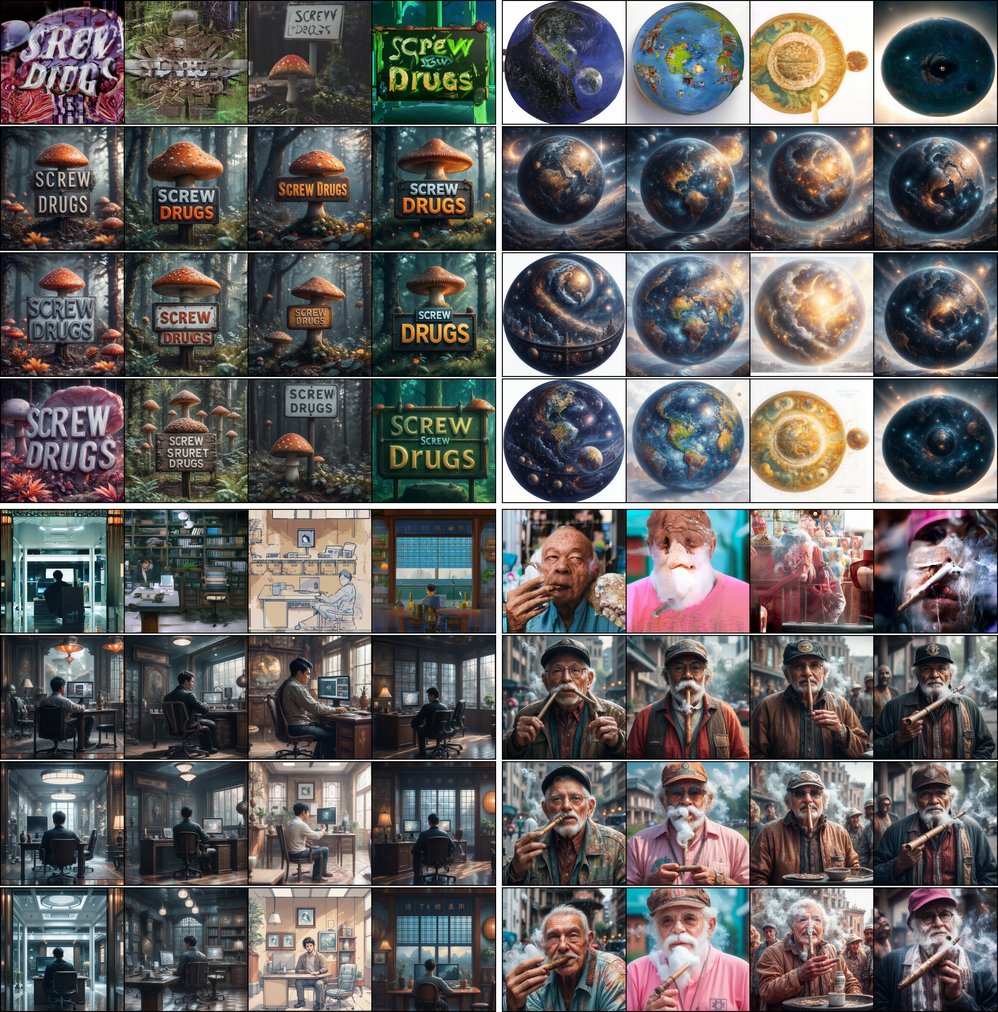}
  \caption{Saved prompts 9--12, left to right and top to bottom: ``A sign that says screw drugs. Mythical mushroom forest background''; ``The universe is a spheroid region 705 meters in diameter by Clara Peeters''; ``a man sitting in front of desk and he is working with computer\ldots''; ``Old people smoking big fat blunts like rappers''. Rows within each block: base model; NFT after 500 rollouts; late activation at $\tau = 0.96$; at $\tau = 0.85$.}
  \label{fig:all16-2}
\end{figure*}

\begin{figure*}[p]
  \centering
  \includegraphics[width=\linewidth,height=0.86\textheight,keepaspectratio]{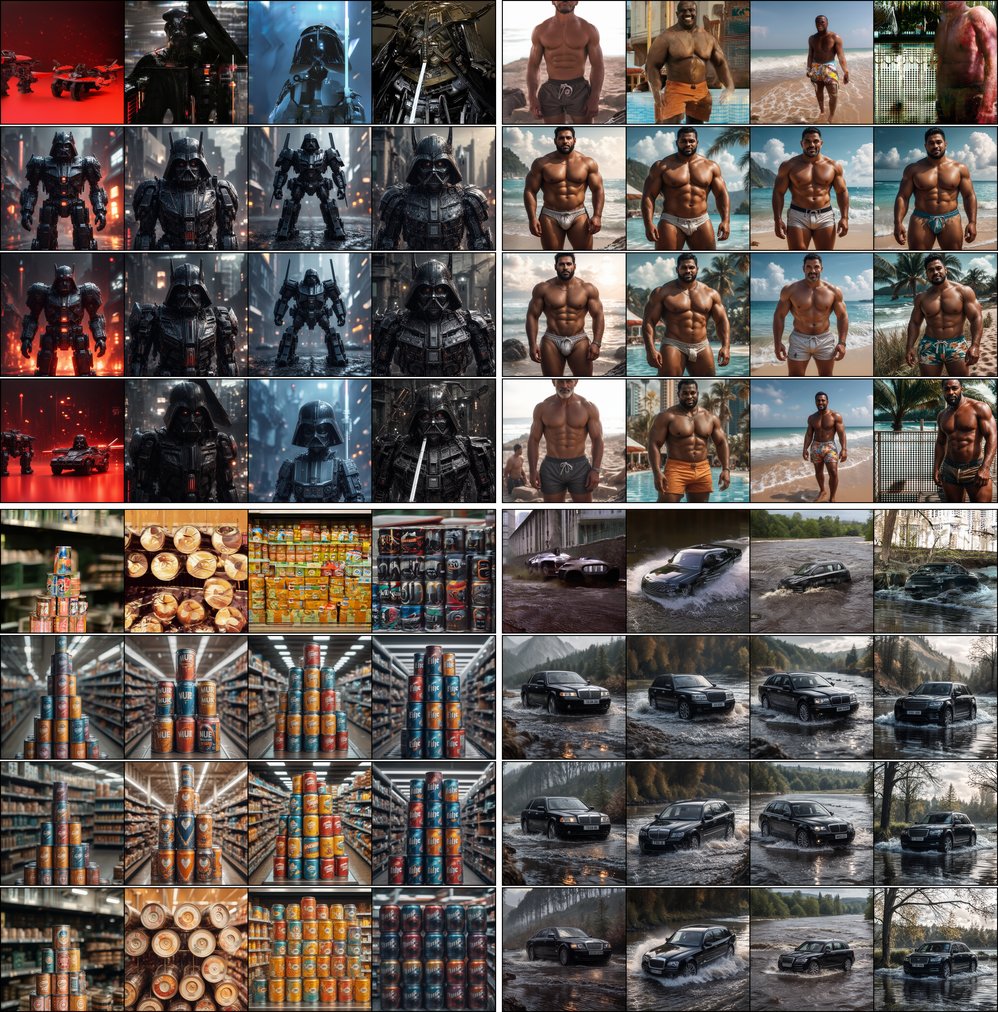}
  \caption{Saved prompts 13--16, left to right and top to bottom: ``A HD photograph of a Darth Vader themed Decepticon\ldots''; ``a Pulitzer Prize photo wide-angle photo of a very handsome beefy Malay married mature man\ldots''; ``cans stacked on top of each other in a pyramic shape at the grocery store''; ``a black Rover75 car being driven through a river''. Rows within each block: base model; NFT after 500 rollouts; late activation at $\tau = 0.96$; at $\tau = 0.85$.}
  \label{fig:all16-3}
\end{figure*}

Figure~\ref{fig:first-step} shows the first step of the sampling path for all six prompts whose paths we rendered for Figures~1 and~2 of the main paper.


\section{Implementation details}
\label{sec:impl}
\paragraph{Training.} SD3.5-Medium (revision b940f670), LoRA rank 32 and $\alpha = 64$ on the transformer, $512^2$, guidance scale 1, 10-step rollouts with shift 3. NFT: DPM2 rollouts, ten training times per endpoint at the rollout grid, $\beta = 1$ unless stated, advantage clip 5, old-policy rate $\min(0.001\,i, 0.5)$, evaluation EMA $0.9$, AdamW at $3\times10^{-4}$, one update per rollout. ART: two disjoint updates per rollout, trust-region mask, $3\times10^{-4}$ at paper scale and $1.5\times10^{-4}$ at small scale. Paper scale runs on four H100 GPUs (about 151 GPU hours for 500 rollouts for both NFT and renoised ART); small scale runs on one H100 or one B200 (NFT: 2.8 and 1.9 minutes per rollout).

\paragraph{Evaluation.} 256 PickScore test prompts, a fixed random order, seeds keyed by prompt and seed index so that every checkpoint and schedule sees the same noise, 40-step first-order ODE. Latent diversity is the mean pairwise RMS distance between a prompt's four latents; CLIP diversity the mean pairwise cosine distance of CLIP ViT-L/14 image embeddings (the CLIPScore model; PickScore uses ViT-H/14); DINO diversity the same with DINO ViT-B/16 CLS embeddings; Vendi uses a cosine kernel on a prompt's 16 embeddings in the 16-seed evaluation; drift is the RMS latent distance to the base model's sample from the same noise. NFT and Flow-GRPO-Fast use their evaluation EMA weights and ART its live weights.

\paragraph{Seeds and clusters.} Within a cluster, runs with the same seed share their first rollout exactly; across clusters they diverge by the second rollout, so we treat them as separate runs and never mix clusters in a table. Five NFT runs on two clusters at 300 rollouts have standard deviation $0.086$. We fixed the rule for screening NFT variants (Sec.~\ref{sec:more}, Screened NFT variants) before any variant had a held-out result, and report the diversity rule as amended after seeing renoised ART and one replay checkpoint.

\paragraph{Code.} The training, evaluation, table and figure code accompanies this supplement and will be released. Every table in the paper and this supplement is generated from the run summaries by one script.

\end{document}